\ifx\pdfminorversion\undefined\else\pdfminorversion=7\fi
\RequirePackage{fix-cm}
\documentclass[11pt]{article}

\PassOptionsToPackage{table}{xcolor}
\usepackage{iftex}
\ifPDFTeX
  \usepackage[T1]{fontenc}
  \usepackage[utf8]{inputenc}
\fi
\usepackage{textcomp}
\usepackage[preprint]{acl}

\usepackage{times}
\usepackage{latexsym}
\usepackage{microtype}
\usepackage{mathtools}
\usepackage{amssymb,amsmath,amsthm}
\usepackage{graphicx}
\usepackage{booktabs}
\usepackage{colortbl}
\usepackage{tabularx}
\usepackage{longtable}
\usepackage{array}

\definecolor{myred}{RGB}{156, 39, 33}
\definecolor{myblue}{RGB}{31, 90, 153}
\definecolor{mygreen}{RGB}{46, 125, 50}

\newcommand{\fcell}[1]{\cellcolor{gray!15}#1}

\newcommand{\method}{VistaSpec}

\newtheorem{proposition}{Proposition}
\newtheorem{lemma}{Lemma}

\title{\method{}: Preventing Speculative Decoding Degradation\\in Long-Horizon Multimodal Agents}

\author{
    \textbf{Hengjie Zhu\textsuperscript{1,2,7}\thanks{Equal contribution.},
    Bo Wang\textsuperscript{3,7}\footnotemark[1],
    Zhiyong Cao\textsuperscript{2,4,5,7},
    Xinze Liu\textsuperscript{1,2},
    Peng Fu\textsuperscript{1},}\\
    \textbf{Zheng Lin\textsuperscript{1},
    Weiping Wang\textsuperscript{1},
    Peng Xu\textsuperscript{6}\thanks{Corresponding authors.},
    Dayan Wu\textsuperscript{1}\footnotemark[2],
    Sicheng Zhou\textsuperscript{7}\footnotemark[2]}\\[5pt]
    \footnotesize\textsuperscript{1}Institute of Information Engineering, Chinese Academy of Sciences \quad
    \textsuperscript{2}University of Chinese Academy of Sciences\\
    \footnotesize\textsuperscript{3}Institute of Hydrobiology, Chinese Academy of Sciences \quad
    \textsuperscript{4}Institute of Automation, Chinese Academy of Sciences\\
    \footnotesize\textsuperscript{5}Zhongguancun Academy \quad
    \textsuperscript{6}College of Biological Sciences and Technology, Yili Normal University \quad
    \textsuperscript{7}TraceLite AI\\[2pt]
    \small\texttt{\{zhuhengjie, wudayan\}@iie.ac.cn, zsicheng74@gmail.com}
}

\begin{document}
\maketitle

\begin{abstract}
Recent works accelerate vision-language generation via speculative decoding with lightweight feature-level drafters. However, we find that directly applying existing drafters to long-horizon multimodal agents suffers from steady speedup erosion as interaction turns accumulate. We further analyze the causes of this degradation through controlled experiments, tracing it to unpruned drafter caches with rotary position gaps and past-image shifts in target hidden features. Based on these findings, we introduce \textbf{\method{}}, a lossless, retraining-free framework that manages agent history along two dimensions: \textcolor{mygreen}{\textbf{drafter context}} and \textcolor{myblue}{\textbf{feature alignment}}. For drafter context, we propose \textcolor{mygreen}{\textbf{Turn-Aware Context Compaction}}, which physically prunes distant turns from the draft cache into contiguous gap-free positions to bound latency and restore local attention. For feature alignment, we propose \textcolor{myblue}{\textbf{Visually Gated Feature Rectification}}, which gates a low-rank multi-depth residual on hidden-history target attention mass to realign shifted target features without environment labels. Experiments across three target architectures, seven drafters, and four long-horizon benchmarks show that \method{} eliminates trajectory erosion with exact greedy outputs, achieving up to \textbf{5.87$\times$} decode speedup over autoregressive decoding and \textbf{2.32$\times$--2.92$\times$} over native drafters.
\end{abstract}

\section{Introduction}
\label{sec:intro}

\begin{figure}[!t]
  \centering
  \includegraphics[width=\columnwidth]{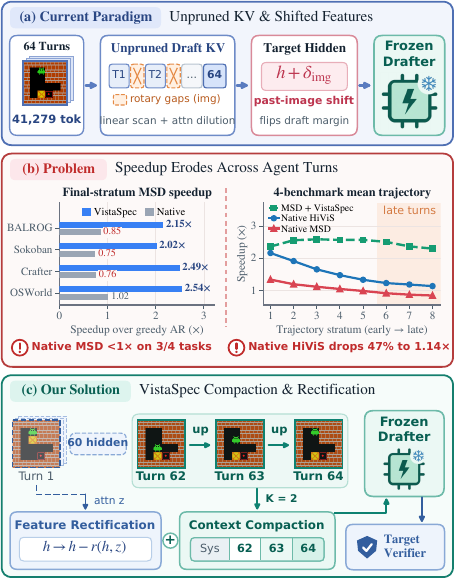}
  \caption{\textbf{Problem overview and \method{} solution.} (a) Standard multi-turn speculative decoding carries an unpruned draft cache with rotary gaps while reading past-image-shifted target features. (b) Across 50 held-out trajectories per benchmark on Qwen2.5-VL-7B, native MSD falls below $1\times$ parity on three of four tasks in late turns, whereas \method{} sustains $>2\times$. (c) At turn 64, \method{} compacts recent turns 62--64 contiguously and gates feature rectification on omitted-history attention $z$, verifying losslessly against the full trajectory.}
  \label{fig:intro-teaser}
\end{figure}

Vision-language models are shifting from isolated visual question answering to long-horizon agents that navigate embodied worlds, plan in games, and operate desktop and web interfaces~\citep{paglieri2024balrog,wang2025vagen,hafner2022crafter,xie2024osworld,deng2023mind2web,koh2024visualwebarena,cheng2024seeclick,rawles2025androidworld}. Because each turn appends a new screenshot alongside tool calls or reasoning, prompts expand to 20k--40k tokens over 50--64 turns and autoregressive decoding becomes a primary latency bottleneck. Existing efforts to accelerate generation rely on speculative decoding~\citep{stern2018blockwise,leviathan2023fast,chen2023accelerating}, training lightweight chain, tree, block, or multimodal drafters~\citep{li2025eagle3,zhou2024distillspec,zhang2025hass,dflash2026,hivis2025,msd2025} whose proposals are verified in parallel with exact greedy outputs so errors never compound across episodes. However, for long-horizon multimodal agents, strong single-turn drafting is not sufficient: how drafters behave as multimodal interaction history accumulates across dozens of turns governs \textbf{trajectory-level speedup}.

To diagnose why existing drafters degrade in long-horizon multimodal agents, we evaluate heterogeneous target architectures and drafter designs across four interactive benchmarks in Section~\ref{sec:preliminaries}. First, Section~\ref{sec:find-erosion} shows that as turns accumulate, native decode speedup erodes steadily across model families. Figure~\ref{fig:intro-teaser}b highlights MSD, which falls below 1.0$\times$ on three benchmarks while single-turn visual question answering stays flat; controlled replays rule out harder late outputs and action loops, as accepted length halves on non-repetitive Ubuntu desktop trajectories while Gemma~4 EAGLE-3 loses 57\% speedup from tripled draft latency. Second, Sections~\ref{sec:find-dilution} and~\ref{sec:find-shift} trace this erosion to two coupled history channels illustrated in Figure~\ref{fig:intro-teaser}a and Figures~\ref{fig:dilution-gaps} and~\ref{fig:feature-shift}: older turns inflate drafter cache scans, dilute local attention, and leave rotary position gaps~\citep{su2024roformer}, while accumulating past image tokens progressively shift target hidden representations away from the single-turn regime on which frozen drafters were trained, flipping proposals across narrow logit margins.

Thus our research question is: \textbf{how can a speculative drafter remain accurate and fast when multimodal interaction history keeps growing?} We address lossless agentic drafting along two complementary dimensions, \textcolor{mygreen}{\emph{drafter context}} and \textcolor{myblue}{\emph{feature alignment}}, and introduce \textbf{\method{}} in Figure~\ref{fig:intro-teaser}c and Section~\ref{sec:method}, a lossless, retraining-free runtime framework acting strictly at the drafter interface while verifying over the full trajectory. For \textbf{\textcolor{mygreen}{drafter context}}, \textbf{\textcolor{mygreen}{Turn-Aware Context Compaction}} physically evicts distant turns from the draft key-value cache at complete turn boundaries and re-indexes retained tokens into contiguous gap-free positions, bounding per-cycle drafting cost to a constant while restoring local attention. For \textbf{\textcolor{myblue}{feature alignment}}, \textbf{\textcolor{myblue}{Visually Gated Feature Rectification}} reads hidden-history target prefill attention mass at negligible cost to gate a lightweight low-rank residual calibrated across draft depths or parallel block positions, pulling shifted target features back toward the single-turn regime without environment labels and shutting off cleanly when no history is hidden.

We evaluate \method{} in Section~\ref{sec:experiments} across full-attention Qwen2.5-VL-7B~\citep{bai2025qwen25vl}, interleaved-attention Gemma~4 12B~\citep{gemma2025}, and hybrid linear-attention Qwen3.5-9B~\citep{qwen35_2026,yang2024gateddeltanet} with seven drafters over 600 held-out trajectories and over 25{,}600 formal measurements. Across full-attention drafters, \method{} eliminates trajectory erosion with exact greedy outputs, reaching up to \textbf{5.87$\times$} decode speedup over autoregressive decoding, \textbf{2.32$\times$--2.92$\times$} gains over native drafters, and reversing sub-autoregressive MSD from 0.83$\times$ and 0.87$\times$ to 2.35$\times$ and 2.54$\times$. Our main contributions are summarized as follows:
\begin{itemize}\setlength{\itemsep}{2pt}\setlength{\parskip}{0pt}\setlength{\topsep}{3pt}
    \item \textbf{Dual-channel trajectory diagnosis:} We trace long-horizon speculative decoding erosion via controlled probes to two coupled causes: drafter cache bloat with attention dilution and rotary gaps, and past-image shifts in target hidden features.
    \item \textbf{Unified lossless framework:} We propose \textbf{\method{}}, a retraining-free interface pairing \textbf{\textcolor{mygreen}{Turn-Aware Context Compaction}} with \textbf{\textcolor{myblue}{Visually Gated Feature Rectification}} across chain, tree, and block drafters with exact greedy verification and formal guarantees.
    \item \textbf{Cross-architecture validation:} Across three vision-language architectures and four benchmarks, we verify complementary gains, zero-shot transfer, single-turn visual question answering safety, and a horizon rule matching turn retention to drafter attention span.
\end{itemize}

\section{Preliminaries: Trajectory Degradation in Multimodal Agents}
\label{sec:preliminaries}

Our testbed spans BALROG~\citep{paglieri2024balrog}, Sokoban in VAGEN~\citep{wang2025vagen}, Crafter~\citep{hafner2022crafter}, and OSWorld-Verified replay~\citep{xie2024osworld} over 50--64 interaction \emph{turns} as prompts grow from 2.2k--3.4k to 24k--40k tokens, alongside zero-history ScienceQA~\citep{lu2022scienceqa} and AI2D~\citep{kembhavi2016ai2d}. Three \emph{target model} families pair with five \emph{drafter} designs: HiViS~\citep{hivis2025} and MSD~\citep{msd2025} on Qwen2.5-VL-7B~\citep{bai2025qwen25vl}, EAGLE-3~\citep{li2025eagle3} and DFlash~\citep{dflash2026} on Gemma~4 12B~\citep{gemma2025}, and MMFlash on Qwen3.5-9B~\citep{qwen35_2026}. Greedy verification matches \emph{autoregressive decoding} token for token. Each drafting-verification round forms a \emph{speculative cycle}; we report \emph{accepted length} per cycle, \emph{acceptance rate}, \emph{decode speedup} over autoregressive decoding, and \emph{end-to-end speedup} including prefill, detailed in Appendix~\ref{app:setup}.

\begin{figure}[t]
  \centering
  \includegraphics[width=\columnwidth]{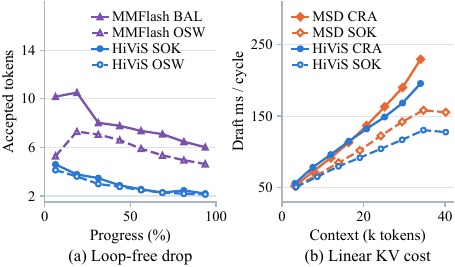}
  \caption{\textbf{Core acceptance and latency bottlenecks.} (a) Accepted length declines even on non-repetitive OSWorld GUI reasoning and Sokoban. (b) Unpruned drafter forward time per cycle grows linearly with context length.}
  \label{fig:core-bottlenecks}
  \vspace{-4pt}
\end{figure}

\subsection{Phenomenon: Speculative Decoding Erodes Over Agent Trajectories}
\label{sec:find-erosion}

Across 600 held-out trajectories spanning four benchmarks, \textbf{growing interaction history steadily erodes decode speedup} across target architectures and drafter families. Figure~\ref{fig:intro-teaser}b shows the trend for MSD. Appendix Figures~\ref{fig:app-speedup-erosion}--\ref{fig:app-image-ablation} give per-benchmark curves and turn-one visual grounding controls. Qwen2.5-VL HiViS falls monotonically from 1.99$\times$--2.27$\times$ to 1.04$\times$--1.22$\times$, and MSD drops below 1.0$\times$ parity to 0.75$\times$--0.85$\times$ on three benchmarks. General and block drafters decline after brief early syntax warmup: Gemma~4 EAGLE-3 loses 54\%--62\% across games, DFlash falls 19\%--24\%, and Qwen3.5 MMFlash drops from 2.95$\times$ to 1.87$\times$ on BALROG, whereas zero-history ScienceQA and AI2D stay flat at 1.59$\times$--1.64$\times$.

Harder late outputs or action loops do not explain this erosion. On non-repetitive OSWorld-Verified replay with fresh screenshots and unique 200-word reasoning at every turn, HiViS accepted length still halves from 4.13 to 2.13 and MMFlash falls from 7.30 to 4.63 in Figure~\ref{fig:core-bottlenecks}a, matching Sokoban and BALROG while identical early-late replies lose 28\% speedup. Meanwhile, as prompts expand to 34k--40k tokens, unpruned drafter cycle time rises linearly from 45--56\,ms to 128--196\,ms for HiViS and from 52\,ms to 229\,ms for MSD in Figure~\ref{fig:core-bottlenecks}b; even where Gemma~4 EAGLE-3 keeps accepted length flat near 6.0 tokens, cycle latency hits 343\% and cuts speedup by 57\% in Appendix Figure~\ref{fig:app-dual-bottleneck}, demonstrating \textbf{dual latency and acceptance bottlenecks}.

\begin{figure}[t]
  \centering
  \includegraphics[width=\columnwidth]{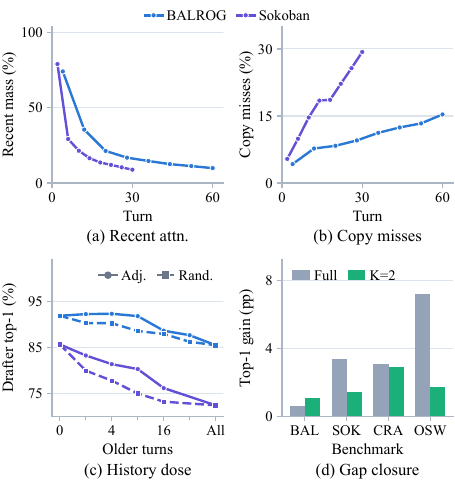}
  \caption{\textbf{Drafter attention dilution and position gaps.} (a) HiViS attention share on the current and two latest turns across 24 BALROG and Sokoban tasks. (b) Local-copy miss rate. (c) Late-turn drafter top-1 with adjacent or random older turns. (d) Top-1 gain from position compaction under full context and $K=2$.}
  \label{fig:dilution-gaps}
  \vspace{-4pt}
\end{figure}

\subsection{Cause I: Older Turns Dilute Drafter Attention and Create Position Gaps}
\label{sec:find-dilution}

Tool syntax, state grounding, and step checks rely on the system prompt, current turn, and two most recent turns. Recomputing HiViS attention on 24 BALROG and 24 Sokoban tasks from 1.4k--2.3k to 14k--21k tokens shows \textbf{attention on the current and two most recent turns plunging} from 74.2\% to 9.9\% on BALROG and from 79.1\% to 8.9\% on Sokoban in Figure~\ref{fig:dilution-gaps}a, echoing long-context dilution~\citep{liu2024lost}. Misses at unambiguous local-copy tokens from the current or two latest turns rise from 4.2\% to 15.3\% on BALROG and from 5.4\% to 29.3\% on Sokoban in Figure~\ref{fig:dilution-gaps}b, with lower source attention at misses on all 24 tasks.

\begin{figure*}[t]
  \centering
  \includegraphics[width=0.89\textwidth]{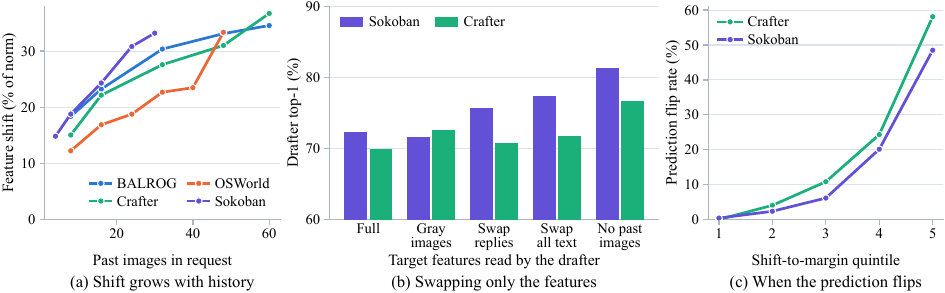}
  \caption{\textbf{Target feature shift from past image tokens.} (a) Relative norm shift of target reply features with versus without past images by past image count. (b) Late-turn drafter top-1 on Sokoban and Crafter when swapping target features across real, gray, clean-swapped, and image-free inputs. (c) Flip rate by shift-to-margin quintile.}
  \label{fig:feature-shift}
  \vspace{-6pt}
\end{figure*}

Fixing full-history target features while adding older turns to the recent two-turn window lowers drafter top-1 from 85.6\% to 72.4\% on Sokoban and from 91.9\% to 85.4\% on BALROG in Figure~\ref{fig:dilution-gaps}c, with random older turns costing up to 5.3 and 3.2 extra points over adjacent turns. Omitting past images or turns under original rotary indices~\citep{su2024roformer} leaves gaps of hundreds of positions: across 63 formal requests and 6{,}684 tokens, \textbf{position compaction lifts top-1 on all four benchmarks} by 0.6--7.2 points under full context, including 75.8\% to 83.0\% on OSWorld, 80.3\% to 83.6\% on Sokoban, and 76.9\% to 80.0\% on Crafter, and by 1.1--2.9 points unrectified and 1.5--3.1 points rectified under a two-turn window, averaging 2.01 points in Figure~\ref{fig:dilution-gaps}d and Appendix Table~\ref{tab:app-compaction}. A simple window restores BALROG accepted length from 3.61 to 4.56 but lifts Sokoban only from 2.69 to 3.17 against 4.16 early in Appendix Figure~\ref{fig:app-window}, pointing beyond the drafter context.

\subsection{Cause II: Past Image Tokens Shift Target Features from the Drafter Regime}
\label{sec:find-shift}

Feature-level drafters~\citep{li2024eagle,li2025eagle3,hivis2025} are trained on clean single-turn target features, whereas over long episodes even a drafter hiding past images reads target features computed over the full multi-image history; accumulating past image tokens shift those target representations away from the frozen drafter's training regime. Replacing late Sokoban past screenshots with same-size gray images fixes length and positions while erasing pixel content: drafter top-1 is 72.4\% with real images and 71.7\% with gray images, versus 81.4\% without past image tokens, \textbf{proving token presence rather than pixel semantics drives the drop}. Target feature shift grows across all four benchmarks from 12\%--18\% of the clean norm early to 33\%--37\% late in Figure~\ref{fig:feature-shift}a; swapping only text-row features to clean past-image-free features lifts Sokoban top-1 from 72.4\% to 77.4\%, or 56\% of the 9.0-point removal gain, and recovers 1.9 of 6.8 points, or 28\%, on Crafter in Figure~\ref{fig:feature-shift}b.

Grouping output tokens into quintiles of feature-shift norm over clean top-2 drafter logit margin shows when shifts flip proposals: in Figure~\ref{fig:feature-shift}c, greedy predictions flip on \textbf{0.4\% of Sokoban tokens and 0.0\% on Crafter in quintile one, versus 48.5\% and 58.1\% in quintile five}, all on in-history tokens where the shift crosses the local margin.

\subsection{From Single-Turn to Trajectory Drafting}
\label{sec:converge}

Accelerating long-horizon multimodal agents requires managing both drafter history and cross-turn feature shift rather than strengthening single-turn drafters alone. Because copy cues stay local while older turns inflate cache scans, dilute attention across position gaps, and shift target features from the drafter regime, Section~\ref{sec:method} pairs \textcolor{mygreen}{\textbf{Turn-Aware Context Compaction}} in Section~\ref{sec:compaction} with \textcolor{myblue}{\textbf{Visually Gated Feature Rectification}} in Section~\ref{sec:rectification}. Both act strictly at the drafter interface without retraining, keeping \textbf{target verification lossless} and leaving first-turn pixel grounding orthogonal.


\section{\method{}: Lossless History Management for Agent Drafters}
\label{sec:method}

\begin{figure*}[t]
  \centering
  \includegraphics[width=\textwidth]{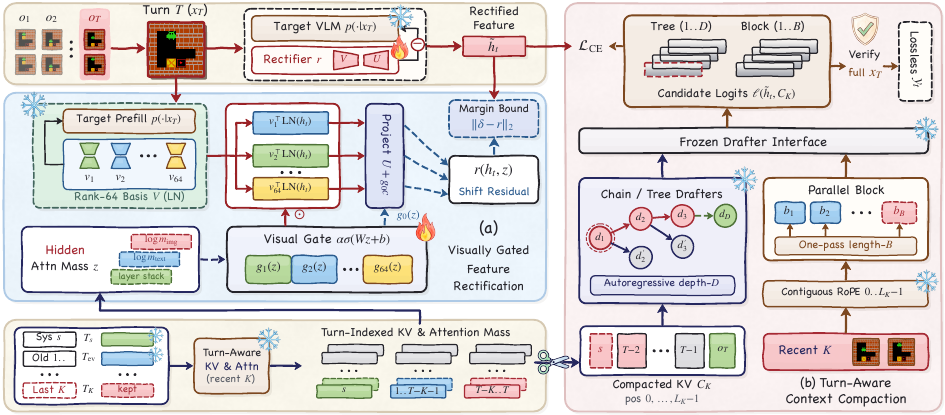}
  \caption{\textbf{Overview of \method{} across chain, tree, and block drafters.} Along the top and bottom cream rails, the frozen target model (snowflake) prefills under full $x_T$ and exposes features $h_t$ with zero-anchored hidden-history attention log-masses $z$. \textbf{(a)} \textcolor{myblue}{Visually gated feature rectification} trains only a lightweight rank-64 residual adapter $r(h_t, z)$ (flame) to align $\tilde{h}_t = h_t - r(h_t, z)$ under cross-entropy $\mathcal{L}_{\mathrm{CE}}$. \textbf{(b)} \textcolor{mygreen}{Turn-aware context compaction} prunes older turns into contiguous cache $C_K$ at positions $0, \dots, L_K - 1$ for frozen chain, tree, or parallel block drafters, while full-$x_T$ verification keeps output $y_t$ strictly lossless.}
  \label{fig:method-overview}
  \vspace{-6pt}
\end{figure*}

To counter drafter attention dilution with position gaps in Section~\ref{sec:find-dilution} and target feature shift in Section~\ref{sec:find-shift}, we introduce \method{}. At turn $T$, the agent receives $x_T = (s, o_1, a_1, \dots, o_{T-1}, a_{T-1}, o_T)$ with system prompt $s$, multimodal observations $o_i$, and replies $a_i$. The target model $p$ decodes $y_t = \arg\max_v p(v \mid x_T, y_{<t})$ greedily and exposes hidden features $h_t \in \mathbb{R}^d$ to either single-layer chain and tree drafters such as HiViS~\citep{hivis2025}, MSD~\citep{msd2025}, and EAGLE-3~\citep{li2025eagle3} of depth $D$, or multi-layer parallel block drafters such as DFlash~\citep{dflash2026} and MMFlash of block length $B$. As shown in Figure~\ref{fig:method-overview}, \method{} combines \textcolor{mygreen}{Turn-Aware Context Compaction} and \textcolor{myblue}{Visually Gated Feature Rectification} without retraining any drafter. Because \method{} modifies only drafter inputs while the target model verifies every candidate under full $x_T$~\citep{leviathan2023fast,chen2023accelerating,miao2024specinfer}, greedy verification remains strictly token-for-token lossless, as shown in Appendix~\ref{app:proofs}.

\subsection{\texorpdfstring{\textcolor{mygreen}{Turn-Aware Context Compaction}}{Turn-Aware Context Compaction}}
\label{sec:compaction}

Unlike token-count windows that split interactions or drop the system prompt, turn-aware pruning slices the drafter's context along whole-turn boundaries. Specifically, the retained visible set $C_K \subseteq C$ keeps the system prompt, the latest $K$ complete observation-reply pairs, the current observation $o_T$, and newly drafted tokens. We set $K = 2$ by default for full-attention drafters and align $K$ to the local window span for sliding-window drafters, such as $K = 8$ at a 4{,}096-token window. Physically evicting older tokens $C \setminus C_K$ from the draft key-value cache after prefill, rather than masking attention, bounds per-cycle cost at $\mathcal{O}(1)$ and cuts draft latency at 34k--40k tokens from 128--229\,ms to a constant 23--53\,ms.

Intuitively, as older history tokens in $C \setminus C_K$ accumulate, softmax attention spreads probability mass over distant turns and dilutes the drafter readout over relevant copying positions $R$. Pruning $C$ to $C_K$ monotonically restores attention mass on $R$ whenever $R \subseteq C_K$, as formalized in Appendix~\ref{app:proofs}. Conversely, when active copying sources fall outside $C_K$, overly aggressive pruning omits useful context: history-free drafting at $K = 0$~\citep{dlite2026} loses recent reply syntax, whereas local sliding-window drafters already bound far-history dilution and prefer $K$ matched to their window span, as verified in Section~\ref{sec:horizon}.

Second, hiding visual tokens and evicting older turns under original indices leaves wide rotary position gaps~\citep{su2024roformer}. Contiguous position re-indexing closes every gap without parameters: each kept row $j \in C_K$ receives the compact position $\tilde{\pi}_j$ it would occupy in the shortened request $\tilde{x}_K$ formed solely by $C_K$, mapping 1D indices to $0, 1, \dots, L_K - 1$ for $L_K = \lvert C_K \rvert$. With identical input target features on $C_K$, this matches the drafter's native short-request position regime for both single-layer chain or tree drafters and multi-layer block drafters, as established in Appendix~\ref{app:proofs}. Specifically, HiViS on Qwen2.5-VL~\citep{bai2025qwen25vl} plus EAGLE-3, DFlash, and MMFlash on Gemma~4~\citep{gemma2025} and Qwen3.5~\citep{qwen35_2026} assign contiguous 1D indices $0, \dots, L_K - 1$ to kept rows and sequential indices from $L_K$ onward to drafted tokens; MSD~\citep{msd2025} uses consecutive cache slots and shifts later tree offsets by the pruned-row count, avoiding its 32k ceiling; and 3D multimodal RoPE~\citep{bai2025qwen25vl} shifts each contiguous kept span uniformly across all three axes while preserving each retained image's 2D grid.

\subsection{\texorpdfstring{\textcolor{myblue}{Visually Gated Feature Rectification}}{Visually Gated Feature Rectification}}
\label{sec:rectification}

Even after compacting the drafter cache to $C_K$, target features $h_t$ remain computed over full $x_T$, where accumulating past image tokens shift $h_t$ away from the clean single-turn state $\bar{h}_t$ expected by the frozen drafter, as shown in Section~\ref{sec:find-shift}. Without retraining target or drafter weights, we calibrate a lightweight residual adapter $r_\theta(h_t, z)$ that subtracts the estimated shift from $h_t$ online to restore the drafter's decision margins; Appendix~\ref{app:proofs} formalizes the resulting margin-preservation bound and concave hidden-image attention growth.

During full-context target prefill over an $N$-token prompt, we sum the final prompt token's head-averaged attention weights separately over the hidden past image tokens and hidden past text tokens excluded from $C_K$ in each full-attention layer $\ell \in \mathcal{L}_{\mathrm{full}}$, obtaining layerwise masses $m_{\mathrm{img}}^{(\ell)}$ and $m_{\mathrm{text}}^{(\ell)}$. A zero-anchored log-ratio transform ($\varepsilon = 10^{-4}$) normalized by calibration RMS $\rho_u$ forms the gating signal $z$ at $1/N$ of prefill attention:
\begin{equation}
  \begin{aligned}
    u^{(\ell)} &= \bigl[\log(1 + m_{\mathrm{img}}^{(\ell)} / \varepsilon),\; \log(1 + m_{\mathrm{text}}^{(\ell)} / \varepsilon)\bigr], \\
    z &= u / \rho_u, \quad u = \bigl[u^{(\ell)}\bigr]_{\ell \in \mathcal{L}_{\mathrm{full}}}.
  \end{aligned}
  \label{eq:z-norm}
\end{equation}
When no history is hidden, as on Turn~1 or single-turn VQA, $m_{\mathrm{img}}^{(\ell)} = m_{\mathrm{text}}^{(\ell)} = 0$ identically gives $u = z = 0$.

Conditioned on $u$, $z$, and generated-reply feature $h_t$, the rank-64 adapter outputs residual $r_\theta(h_t, z)$ and rectified drafter input $\tilde{h}_t$:
\begin{equation}
  \begin{aligned}
    g(z) &= \alpha(u)\,\sigma(W_g z + b_g), \\
    g_0(z) &= \alpha_0(u)\,\sigma(w_{g_0}^\top z + b_{g_0}), \\
    r_\theta(h_t, z) &= U\bigl(g(z) \odot V\,\mathrm{LN}(h_t)\bigr) + g_0(z)\,c, \\
    \tilde{h}_t &= h_t - r_\theta(h_t, z),
  \end{aligned}
  \label{eq:rectifier}
\end{equation}
with positive envelopes $\alpha(u) = \tanh(w_\alpha^\top u)$, $\alpha_0(u) = \tanh(w_{\alpha_0}^\top u)$ ($w_\alpha, w_{\alpha_0} > 0$), parameter-free $\mathrm{LN}$, rank-64 $V, U$~\citep{hu2022lora}, and offset $c$. Thus $u = 0$ forces exact shutoff $g(0) = g_0(0) = 0$, and zero-initializing $U, c$ starts from the unmodified drafter. Rectification acts solely on reply rows at each drafter's entry point (final-layer $h_t$ for HiViS/pre-fusion MSD, fused projection for EAGLE-3, normalized target projection for DFlash/MMFlash), leaving $C_K$ untouched.

To calibrate $\theta$ offline with both target $p$ and drafter $q_\phi$ frozen, one teacher-forced target pass per calibration request caches the contiguous compacted prompt $C_K$, prefill gating signal $z$, target entry features, and greedy reply tokens $y$. Applying Equation~\eqref{eq:rectifier} solely to generated reply rows feeds rectified features into $q_\phi$ and routes gradients exclusively to $\theta$. Because raw feature regression weights decision-orthogonal directions equally and single-step loss degrades deeper steps in Section~\ref{sec:ablation}, we minimize joint multi-step cross-entropy. For depth-$D$ chain/tree drafters, each anchor $t$ unrolls $D$ teacher-forced steps over the compacted rectified prefix---pairing the anchor feature with the root token at depth one and the drafter's prior state with ground-truth next tokens thereafter---emitting $\hat{q}_{t, k}^{\mathrm{ch}}$ for $y_{t+k}$:
\begin{equation}
  \mathcal{L}_{\mathrm{CE}}^{\mathrm{ch}}(\theta)
  = -\frac{1}{\lvert \mathcal{V}_{\mathrm{ch}} \rvert}
    \sum_{(t, k) \in \mathcal{V}_{\mathrm{ch}}} \log \hat{q}_{t, k}^{\mathrm{ch}}(y_{t+k}),
  \label{eq:loss-chain}
\end{equation}
averaged over all valid anchor-depth pairs $\mathcal{V}_{\mathrm{ch}}$ in a minibatch. For length-$B$ parallel block drafters, each anchor pairs the compacted rectified prefix with a root-plus-mask block to emit all $B$ distributions $\hat{q}_{t, b}^{\mathrm{blk}}$ in one pass:
\begin{equation}
  \mathcal{L}_{\mathrm{CE}}^{\mathrm{blk}}(\theta)
  = -\frac{1}{\lvert \mathcal{V}_{\mathrm{blk}} \rvert}
    \sum_{(t, b) \in \mathcal{V}_{\mathrm{blk}}} \log \hat{q}_{t, b}^{\mathrm{blk}}(y_{t+b}),
  \label{eq:loss-block}
\end{equation}
averaged over all valid anchor-slot pairs $\mathcal{V}_{\mathrm{blk}}$.

\begin{table*}[t]
\centering
\small
\setlength{\tabcolsep}{5.6pt}
\renewcommand{\arraystretch}{0.84}
\begin{tabular}{@{}lcccc@{}}
\toprule
& \multicolumn{4}{c}{\textbf{Accepted Length / Decode Speedup across Multimodal Agent Benchmarks}} \\
\cmidrule(lr){2-5}
\textbf{Target Model \& Method} & \textbf{BALROG subset} & \textbf{VAGEN Sokoban} & \textbf{Crafter} & \textbf{OSWorld-Verified} \\
\midrule
\multicolumn{5}{@{}l}{\textit{Qwen2.5-VL-7B}} \\
Autoregressive decoding & 8.84 tok/s / 1.00$\times$ & 6.67 tok/s / 1.00$\times$ & 7.76 tok/s / 1.00$\times$ & 8.22 tok/s / 1.00$\times$ \\
\addlinespace[1.5pt]
HiViS & 3.42 / 1.42$\times$ & 2.83 / 1.31$\times$ & 2.91 / 1.22$\times$ & 2.73 / 1.42$\times$ \\
\fcell{HiViS + \method{}} & \fcell{\textbf{5.42} / \textbf{2.65$\times$}} & \fcell{\textbf{5.36} / \textbf{2.60$\times$}} & \fcell{\textbf{5.50} / \textbf{2.65$\times$}} & \fcell{\textbf{5.23} / \textbf{2.69$\times$}} \\
\addlinespace[1.5pt]
MSD & 2.23 / 1.03$\times$ & 1.48 / 0.83$\times$ & 1.72 / 0.87$\times$ & 1.99 / 1.13$\times$ \\
\fcell{MSD + \method{}} & \fcell{\textbf{4.94} / \textbf{2.34$\times$}} & \fcell{\textbf{4.87} / \textbf{2.35$\times$}} & \fcell{\textbf{5.30} / \textbf{2.54$\times$}} & \fcell{\textbf{4.90} / \textbf{2.53$\times$}} \\
\midrule
\multicolumn{5}{@{}l}{\textit{Gemma~4 12B}} \\
Autoregressive decoding & 11.90 tok/s / 1.00$\times$ & 11.49 tok/s / 1.00$\times$ & 11.30 tok/s / 1.00$\times$ & 11.87 tok/s / 1.00$\times$ \\
\addlinespace[1.5pt]
EAGLE-3 & 5.68 / 2.25$\times$ & \textbf{5.85} / 2.23$\times$ & 5.85 / 1.84$\times$ & \textbf{3.62} / 2.40$\times$ \\
\fcell{EAGLE-3 + \method{}} & \fcell{\textbf{5.86} / \textbf{4.54$\times$}} & \fcell{5.67 / \textbf{4.42$\times$}} & \fcell{\textbf{5.87} / \textbf{4.27$\times$}} & \fcell{3.23 / \textbf{2.81$\times$}} \\
\addlinespace[1.5pt]
DFlash & 5.44 / 4.39$\times$ & 5.29 / 4.10$\times$ & 5.20 / 3.79$\times$ & \textbf{3.28} / 3.14$\times$ \\
\fcell{DFlash + \method{}} & \fcell{\textbf{5.85} / \textbf{5.87$\times$}} & \fcell{\textbf{5.80} / \textbf{5.80$\times$}} & \fcell{\textbf{5.75} / \textbf{5.42$\times$}} & \fcell{2.88 / \textbf{3.38$\times$}} \\
\midrule
\multicolumn{5}{@{}l}{\textit{Qwen3.5-9B}} \\
Autoregressive decoding & 11.68 tok/s / 1.00$\times$ & 9.01 tok/s / 1.00$\times$ & 9.73 tok/s / 1.00$\times$ & 10.36 tok/s / 1.00$\times$ \\
\addlinespace[1.5pt]
EAGLE-3 & 6.07 / 2.42$\times$ & \textbf{5.50} / \textbf{2.18$\times$} & \textbf{5.36} / 1.89$\times$ & \textbf{4.91} / 1.92$\times$ \\
\fcell{EAGLE-3 + \method{}} & \fcell{\textbf{6.17} / \textbf{3.00$\times$}} & \fcell{4.59 / 2.14$\times$} & \fcell{5.32 / \textbf{2.64$\times$}} & \fcell{4.79 / \textbf{2.17$\times$}} \\
\addlinespace[1.5pt]
DFlash & 13.56 / 4.99$\times$ & \textbf{11.51} / 4.34$\times$ & 11.00 / 3.69$\times$ & \textbf{10.06} / 3.50$\times$ \\
\fcell{DFlash + \method{}} & \fcell{\textbf{13.59} / \textbf{5.81$\times$}} & \fcell{11.31 / \textbf{4.86$\times$}} & \fcell{\textbf{11.25} / \textbf{4.67$\times$}} & \fcell{9.84 / \textbf{3.72$\times$}} \\
\addlinespace[1.5pt]
MMFlash & 7.69 / 2.11$\times$ & 5.77 / 1.70$\times$ & 5.82 / 1.65$\times$ & 5.77 / 1.63$\times$ \\
\fcell{MMFlash + \method{}} & \fcell{\textbf{12.51} / \textbf{5.04$\times$}} & \fcell{\textbf{6.66} / \textbf{2.56$\times$}} & \fcell{\textbf{9.77} / \textbf{3.94$\times$}} & \fcell{\textbf{8.52} / \textbf{3.18$\times$}} \\
\bottomrule
\end{tabular}
\caption{\textbf{Main speculative decoding results across three target architectures and four agent benchmarks.} Over 50 held-out trajectories and 400 requests per pair, cells report weighted accepted length / decode speedup, with baseline tok/s. \colorbox{gray!16}{Shaded rows} use \method{} with $K = 2$ on full-attention drafters and $K = 8$ on 4k sliding-window Qwen3.5 DFlash; bold marks the higher metric per pair.}
\label{tab:main}
\vspace{-6pt}
\end{table*}

\section{Experiments}
\label{sec:experiments}

\subsection{Experimental Setup}
\label{sec:exp-setup}

We evaluate \method{} on three target models and seven frozen drafters: full-attention Qwen2.5-VL-7B with HiViS and tree MSD; 262k-vocabulary interleaved-attention Gemma~4 12B with chain EAGLE-3 and block DFlash; and non-thinking Qwen3.5-9B, interleaving 24 Gated DeltaNet and 8 full-attention layers, with 7-token EAGLE-3, 15-token DFlash using five 4{,}096-token sliding-window layers plus one global layer, and 15-token full-attention MMFlash. Across BALROG, VAGEN Sokoban, Crafter, and OSWorld-Verified replay, each pair evaluates 50 held-out trajectories disjoint from calibration, freezing 8 stratum midpoints per trajectory for 400 $T/8$-weighted requests on dual A40 GPUs. Unless varied in Section~\ref{sec:horizon}, \method{} uses $K = 2$ on full-attention drafters and $K = 8$ on 4k sliding-window Qwen3.5 DFlash; full setup and cold end-to-end times appear in Appendices~\ref{app:setup} and~\ref{app:extended}.

Each drafter trains one shared 0.47M--0.53M-parameter rank-64 rectifier without benchmark identifiers using AdamW at learning rate $10^{-3}$ and batch size 8 over 189--192 disjoint requests, with depth 6 on Qwen2.5-VL-7B, depth or block length 7 on Gemma~4, and depth 7 or block length 15 on Qwen3.5, selecting the checkpoint maximizing macro-average validation accepted length. Reading 28 full-attention layers on Qwen2.5-VL-7B and 8 on Gemma~4 and Qwen3.5, calibration takes about 15 minutes on one GPU and adds 0.2\% of single-layer drafter multiply-adds per drafted token; full hyperparameters appear in Appendix~\ref{app:setup}.

\subsection{Main Results}
\label{sec:main-results}

Across full-attention multimodal and block drafters, \method{} raises both accepted length and decode speedup in Table~\ref{tab:main}. On Qwen2.5-VL-7B, HiViS speedup rises from 1.22$\times$--1.42$\times$ to \textbf{2.60$\times$--2.69$\times$}, while sub-AR MSD slowdowns of 0.83$\times$ on Sokoban and 0.87$\times$ on Crafter reach 2.35$\times$ and 2.54$\times$, accelerating all 50 tasks per pair within MSD's 32{,}768 limit in Appendix Table~\ref{tab:app-subsets}. On Qwen3.5-9B, full-attention MMFlash gains 1.51$\times$--2.39$\times$ over native drafting, reaching 12.51 accepted tokens and 5.04$\times$ speedup on BALROG.

\begin{figure*}[t]
  \centering
  \includegraphics[width=0.85\textwidth]{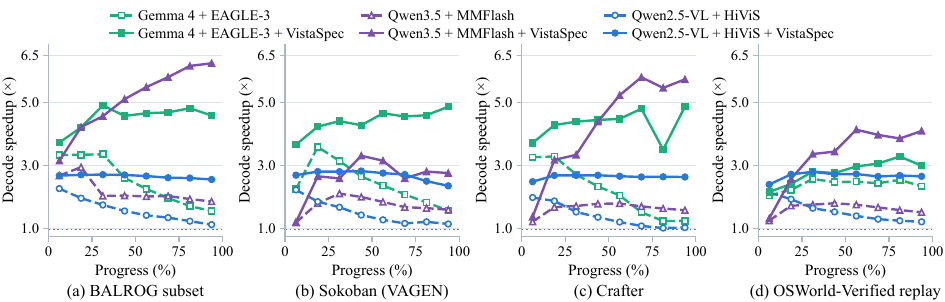}
  \caption{\textbf{Trajectory decode speedup across eight strata before and after \method{}.} On (a) BALROG subset, (b) VAGEN Sokoban, (c) Crafter, and (d) OSWorld-Verified, dashed curves are native and solid curves add \method{}.}
  \label{fig:turn-curve}
  \vspace{-6pt}
\end{figure*}

\begin{table*}[t]
\centering
\small
\setlength{\tabcolsep}{5.6pt}
\renewcommand{\arraystretch}{0.86}
\begin{tabular}{@{}lcccc@{}}
\toprule
& \multicolumn{4}{c}{\textbf{Accepted Length / Decode Speedup on 24-Task Evaluation Set}} \\
\cmidrule(lr){2-5}
\textbf{Variant on Qwen2.5-VL-7B + HiViS} & \textbf{BALROG subset} & \textbf{VAGEN Sokoban} & \textbf{Crafter} & \textbf{OSWorld-Verified} \\
\midrule
Native HiViS & 4.39 / 1.89$\times$ & 2.74 / 1.29$\times$ & 2.98 / 1.23$\times$ & 2.74 / 1.43$\times$ \\
\addlinespace[1.5pt]
+ Turn-aware pruning & 4.97 / 2.51$\times$ & 3.66 / 1.91$\times$ & 4.08 / 2.08$\times$ & 4.26 / 2.23$\times$ \\
+ \textcolor{mygreen}{Turn-aware context compaction} & 5.07 / 2.57$\times$ & 3.98 / 2.04$\times$ & 4.64 / 2.32$\times$ & 4.84 / 2.50$\times$ \\
\addlinespace[1.5pt]
+ \textcolor{myblue}{Feature rectifier} with MSE fit & 5.20 / 2.62$\times$ & 4.42 / 2.23$\times$ & 4.71 / 2.36$\times$ & 4.82 / 2.50$\times$ \\
+ \textcolor{myblue}{Feature rectifier} with single-depth CE & 4.72 / 2.43$\times$ & 4.43 / 2.25$\times$ & 4.19 / 2.13$\times$ & 4.99 / 2.57$\times$ \\
\fcell{+ \textcolor{myblue}{Feature rectifier}, \method{} multi-depth CE} & \fcell{\textbf{5.60} / \textbf{2.78$\times$}} & \fcell{\textbf{5.27} / \textbf{2.55$\times$}} & \fcell{\textbf{5.54} / \textbf{2.67$\times$}} & \fcell{\textbf{5.23} / \textbf{2.68$\times$}} \\
\bottomrule
\end{tabular}
\caption{\textbf{Progressive module and calibration ablation on Qwen2.5-VL-7B + HiViS.} Over 24 tasks and 760 requests, cells report accepted length / decode speedup.}
\label{tab:ablation}
\vspace{-4pt}
\end{table*}

On Gemma~4 12B, pruning older turns removes linear KV overhead in a 262k-vocabulary drafter, lifting EAGLE-3 from 1.84$\times$--2.40$\times$ to 2.81$\times$--4.54$\times$ and pushing DFlash to \textbf{5.87$\times$}. Figure~\ref{fig:turn-curve} extends Figure~\ref{fig:intro-teaser}b and Appendix Figure~\ref{fig:app-speedup-erosion}: whereas native drafters erode over turns, \method{} sustains \textbf{2.36$\times$--6.25$\times$} late-trajectory speedups, with remaining drafters in Appendix Figure~\ref{fig:app-turn-curves}. On Qwen3.5-9B, aligning sliding-window DFlash to $K = 8$ lifts decode speedup across all four benchmarks from 3.50$\times$--4.99$\times$ to \textbf{3.72$\times$--5.81$\times$}, giving \method{} higher decode speedup on \textbf{27 of 28} pairs in Table~\ref{tab:main}; the sole dip is Qwen3.5-9B Sokoban EAGLE-3 at $K = 2$ from 2.18$\times$ to 2.14$\times$, which rises to \textbf{2.89$\times$} at $K = 4$--$8$ as analyzed in Section~\ref{sec:horizon}.

\subsection{Ablations, Generalization, and Safety}
\label{sec:ablation}

\begin{figure}[t]
  \centering
  \includegraphics[width=0.95\columnwidth]{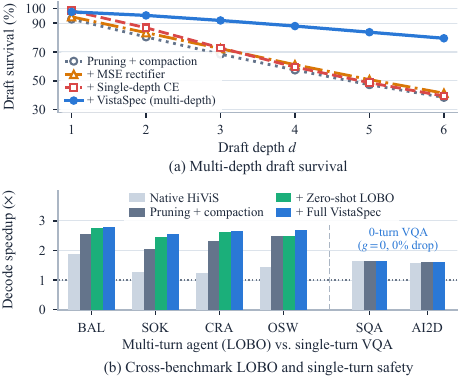}
  \caption{\textbf{Multi-depth survival, zero-shot transfer, and VQA safety on Qwen2.5-VL-7B + HiViS.} (a) Cumulative draft survival across depths 1--6 on 63 held-out requests. (b) Four-fold LOBO speedup and zero-drop VQA safety.}
  \label{fig:rectifier-lobo}
  \vspace{-6pt}
\end{figure}

Table~\ref{tab:ablation} ablates each module and calibration objective on the 24-task, 760-request Qwen2.5-VL-7B HiViS cohort. Turn-aware pruning at $K = 2$ lifts speedup from 1.23$\times$--1.89$\times$ to 1.91$\times$--2.51$\times$, and \textcolor{mygreen}{Turn-Aware Context Compaction} adds 0.10--0.58 accepted tokens to reach 2.04$\times$--2.57$\times$. Adding \textcolor{myblue}{Visually Gated Feature Rectification} with MSE reaches 2.23$\times$--2.62$\times$, whereas single-depth CE drops below compaction on BALROG and Crafter. In Figure~\ref{fig:rectifier-lobo}a, single-depth CE hits 98.6\% depth-1 acceptance yet falls to 83.9\% at depth 3 on self-drafted tokens, whereas multi-depth CE sustains \textbf{95.0\%--97.8\%} conditional acceptance and 79.5\% depth-6 survival versus 38.5\% unrectified.

Figure~\ref{fig:rectifier-lobo}b tests cross-benchmark generalization and single-turn safety in Appendix Table~\ref{tab:app-lobo}. Four-fold leave-one-benchmark-out rectifiers recover \textbf{83\%--93\%} of in-pool speedup gains across games, incur zero negative transfer on OSWorld at 2.50$\times$, and enforce exact zero shutoff ($g = g_0 = 0$) with zero degradation on single-turn ScienceQA and AI2D~\citep{lu2022scienceqa,kembhavi2016ai2d} at 1.66$\times$ and 1.60$\times$. Across 6{,}684 held-out tokens in Appendix~\ref{app:rectifier-probe}, multi-depth CE cuts top-quintile harmful flips by 52\% from 9.05\% to 4.34\% while the zero-anchored gate rises concavely from exact 0.00 on VQA to 0.80. In Appendix Table~\ref{tab:app-rectifier-arch}, a constant offset captures only 54\% of HiViS gains and an ungated adapter degrades VQA to 2.74 tokens at $g = 0.518$; on Gemma~4 EAGLE-3 across 96 requests, visual gating \textbf{doubles} net acceptance gain over static ungated adaptation from +0.20 to +0.40 tokens and lifts speedup from 3.36$\times$ to 3.46$\times$, adding +0.47 tokens in stratum~1 and flipping OSWorld from a $-$0.03 regression to +0.19, while 16 requests recover 84\% of HiViS speedup across ranks 8--128.

\begin{table}[t]
\centering
\footnotesize
\setlength{\tabcolsep}{4.0pt}
\renewcommand{\arraystretch}{0.86}
\begin{tabular}{@{}lccc@{}}
\toprule
\textbf{Drafter Policy} & \textbf{Draft KV} & \textbf{Acc. Len.} & \textbf{Speedup} \\
\midrule
Native HiViS & 12{,}721 & 3.11 & 1.43$\times$ \\
DLite-style, $K = 0$ & 598 & 2.24 & 1.38$\times$ \\
\addlinespace[1.5pt]
StreamingLLM-style & 1{,}312 & 4.55 & 2.32$\times$ \\
H2O-style & 1{,}312 & 4.63 & 2.35$\times$ \\
SnapKV-style & 1{,}312 & 4.01 & 2.10$\times$ \\
\textcolor{mygreen}{Compaction}, $K = 2$ & 1{,}312 & 4.59 & 2.33$\times$ \\
\fcell{Full \method{}} & \fcell{1{,}312} & \fcell{\textbf{5.33}} & \fcell{\textbf{2.61$\times$}} \\
\bottomrule
\end{tabular}
\caption{\textbf{Equal-budget comparison against drafter-side KV compression on Qwen2.5-VL-7B + HiViS.} Averaged across all four benchmarks over 96 stratified held-out requests, the bottom five rows share the same per-request draft KV budget $L_K$ with contiguous positions (per-benchmark splits in Appendix Table~\ref{tab:app-kv-baselines}).}
\label{tab:kv-compression}
\vspace{-6pt}
\end{table}

Table~\ref{tab:kv-compression} compares \method{} against history-free DLite~\citep{dlite2026} and equal-budget drafter adaptations of StreamingLLM~\citep{xiao2024efficient}, H2O~\citep{zhang2023h2o}, and SnapKV~\citep{li2024snapkv} under contiguous positions. DLite drops to 2.24 tokens at 1.38$\times$ and SnapKV scatters budget onto template headers at 2.10$\times$; \textcolor{mygreen}{Compaction} matches StreamingLLM and H2O at $O(1)$ cost, while only \textcolor{myblue}{Feature Rectification} overcomes visual shift to lead every benchmark at \textbf{5.33} tokens and \textbf{2.61$\times$} in Appendix Table~\ref{tab:app-kv-baselines}. Without retraining, \method{} sustains 3.35$\times$--5.13$\times$ speedups under stochastic sampling at $T \in \{0.6, 1.0\}$, widens its $B = 4$ batched lead to 4.05$\times$--4.80$\times$ as native EAGLE-3 stalls at 1.27$\times$ in Appendix~\ref{app:temp-batch}, and delivers 3.24$\times$--4.41$\times$ true end-to-end speedups under target prefix-cache reuse~\citep{kwon2023pagedattention,zheng2024sglang} while saving up to 6.4\,GB VRAM at 2.3--5.2\,ms gate cost in Appendix~\ref{app:prefix-e2e}.

\subsection{Horizon and Architecture Analysis}
\label{sec:horizon}

\begin{figure}[t]
  \centering
  \includegraphics[width=0.95\columnwidth]{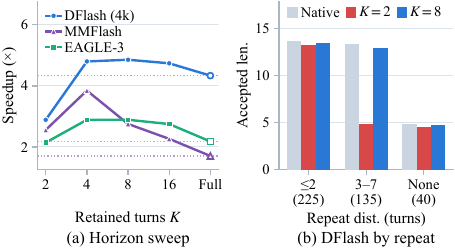}
  \caption{\textbf{Retention horizon and repeat-distance breakdown on Qwen3.5-9B Sokoban.} Over 400 requests, (a) sweeps $K \in \{2, 4, 8, 16\}$ versus full history, and (b) stratifies DFlash by repeat distance.}
  \label{fig:qwen35-horizon}
  \vspace{-6pt}
\end{figure}

To explain why a fixed $K = 2$ lifts Qwen3.5-9B Sokoban MMFlash from 1.70$\times$ to 2.56$\times$ yet drops sliding-window DFlash from 4.34$\times$ to 2.89$\times$, we sweep 24 variants over all 400 requests in Appendix Table~\ref{tab:app-qwen35}. Per Lemma~\ref{lem:dilution}, five of six DFlash layers use a 4{,}096-token sliding window that already blocks far dilution, while MMFlash uses full attention. Meanwhile, 135 requests, or 33.8\%, repeat action text from 3--7 turns back inside DFlash's 4{,}096 window; $K = 2$ cuts DFlash from 13.36 to 4.84 tokens and 5.23$\times$ to 1.85$\times$ solely on those 135 requests in Figure~\ref{fig:qwen35-horizon}b, while 225 $\le 2$-turn repeats rise from 5.31$\times$ to 6.32$\times$ and 40 non-repeats hold at 4.55 vs.\ 4.82.

Once $K$ covers medium-range repeats in Figure~\ref{fig:qwen35-horizon}a, all three drafters surpass full history. MMFlash peaks at $K = 4$ with 9.86 tokens and 3.85$\times$ before decaying at $K = 8, 16$. DFlash rebounds to 4.80$\times$ at $K = 4$ and hits 11.31 tokens and 4.86$\times$ at $K = 8$, restoring 3--7-turn repeats to 12.90 tokens and 5.68$\times$, while EAGLE-3 reaches 5.67 tokens and 2.89$\times$. Cross-model ablations in Appendix~\ref{app:cross-compaction} confirm rectification improves over compaction alone on all 8 Gemma~4 pairs by up to 1.04$\times$, all 4 MSD pairs by 21\%--45\%, and all 12 Qwen3.5 pairs. On non-repetitive Gemma~4 OSWorld-Verified, $K = 0$ collapses to 1.75$\times$--2.02$\times$, whereas $K = 2$ peaks for EAGLE-3 (3.18$\times$ vs.\ 3.12$\times$/3.08$\times$ at $K = 4/8$) and lifts DFlash from 3.24$\times$ to 3.75$\times$ (3.85$\times$ at $K = 4$). Full-attention drafters thus favor $K = 2$ generally and up to $K = 4$ under medium-range loops, whereas sliding-window drafters align $K$ to their window span, such as $K = 8$ at 4k.

\section{Related Work}
\label{sec:related}

Speculative decoding accelerates generation losslessly via parallel verification~\citep{stern2018blockwise,leviathan2023fast,chen2023accelerating}, spanning distillation, tree, and lookahead search~\citep{miao2024specinfer,cai2024medusa,zhou2024distillspec,fu2024lookahead,chen2024sequoia,du2024glide,liu2024kangaroo}, feature drafters~\citep{li2024eagle,li2024eagle2,li2025eagle3,zhang2025hass}, and block-diffusion drafters~\citep{dflash2026,longspark2026,hspec2026}. In VLMs, lower visual acceptance~\citep{gagrani2024specdec,mmspec2026} motivated MSD~\citep{msd2025}, ViSpec~\citep{vispec2025}, FOVEA~\citep{fovea2026}, Glance~\citep{glance2026}, and HiViS~\citep{hivis2025}, which hides visual tokens statically; yet all target single turns and neither prune multi-turn caches, close rotary gaps~\citep{su2024roformer}, nor rectify visual shift.

For long-context and agentic tasks, TriForce~\citep{sun2024triforce} and MagicDec~\citep{chen2024magicdec} sparsify text caches without turn structure or shift, while retrieval and suffix drafters~\citep{saxena2023pld,he2024rest,oliaro2024suffixdecoding} need verbatim matches. Recent agentic designs speculate plans~\citep{speceyes2026}, prune verifiers or visual history lossily~\citep{asymspec2026,specgui2026}, train on text states~\citep{tracespec2026}, or drop history~\citep{dlite2026}. Unlike target KV eviction~\citep{liu2023scissorhands,xiao2024efficient,zhang2023h2o,li2024snapkv,tang2024quest} or visual pruning~\citep{chen2024fastv,zhang2024sparsevlm,shang2025prumerge,yang2025visionzip}, which alter target outputs, \method{} applies \textcolor{mygreen}{compaction} and \textcolor{myblue}{rectification} strictly at the drafter interface, beating equal-budget eviction without retraining while composing with prefix-cache serving~\citep{kwon2023pagedattention,zheng2024sglang}.

\section{Conclusion}
\label{sec:conclusion}

We traced speculative decoding erosion in long-horizon multimodal agents to two history channels: unpruned draft caches with rotary gaps and past-image target feature shift. Without retraining, \method{} pairs \textcolor{mygreen}{Turn-Aware Context Compaction} with \textcolor{myblue}{Visually Gated Feature Rectification}, losslessly accelerating 27 of 28 target-drafter pairs across Qwen2.5-VL-7B, Gemma~4 12B, and Qwen3.5-9B up to 5.87$\times$ while matching $K$ to drafter attention span. It guarantees exact single-turn safety and transfers to stochastic, batched, and prefix-cached episodes.

\clearpage
\section*{Limitations}

First, \method{} targets history-induced trajectory degradation rather than first-turn visual grounding; when generating screen-specific visual nouns on turn one, acceptance remains bounded by the frozen drafter, making \method{} orthogonal to vision-aware draft architectures. Second, our primary protocol evaluates cold prompts to isolate decode latency; Appendix~\ref{app:prefix-e2e} shows that pairing \method{} with cross-turn prefix-cache reuse reuses 96.9\% of target tokens for 3.24$\times$--4.41$\times$ true end-to-end speedups and up to 6.4\,GB memory savings, while full integration with paged-attention and radix-cache serving engines~\citep{kwon2023pagedattention,zheng2024sglang} remains an engineering extension. Third, our formal runs use 7B--12B models in non-thinking mode under a 65k-token ceiling; scaling to larger reasoning-trace agents merits further study. Fourth, because our cluster lacks nested virtualization, OSWorld-Verified is evaluated via offline screenshot replay without live OS mutations.

\section*{Ethics and Artifact Use Statement}

\method{} is strictly lossless and leaves target model outputs, stop conditions, and safety behaviors unchanged, introducing no new deployment risks beyond the base models; all runs execute in isolated offline simulators and recorded traces with zero external side effects. All evaluated models and benchmarks are public research artifacts used under their Apache-2.0, MIT, Gemma, and academic licenses, containing no personally identifiable or private human data. AI assistants aided only language polishing and formatting checks; all experimental designs, implementations, and reported measurements come unaltered from verified formal runs.

\bibliography{references}

\clearpage
\appendix
\makeatletter
\@addtoreset{figure}{section}
\@addtoreset{table}{section}
\makeatother
\renewcommand{\thefigure}{\Alph{section}.\arabic{figure}}
\renewcommand{\thetable}{\Alph{section}.\arabic{table}}


\section{Theoretical Statements and Proofs}
\label{app:proofs}

We follow the notation established in Section~\ref{sec:method}, where all statements concern greedy decoding at zero temperature under the full multimodal trajectory request $x_T$. We first state and prove Lemma~\ref{lem:dilution} and Proposition~\ref{prop:compaction} for \textcolor{mygreen}{\textbf{Turn-Aware Context Compaction}}, then state and prove Proposition~\ref{prop:margin} for \textcolor{myblue}{\textbf{Visually Gated Feature Rectification}}, next derive the concave saturation of hidden-image attention mass motivating our prefill gating signal, and finally confirm exact lossless greedy verification across chain, tree, and parallel block drafters.

\subsection{Attention Dilution and Short-Request Equivalence}

For one drafter head over cached positions $C$ with pre-softmax scores $\{s_j\}_{j \in C}$ and values $\{v_j\}_{j \in C}$, let $R \subsetneq C$ be the nonempty relevant copying positions, $m_C = \sum_{j \in R} e^{s_j} / \sum_{j \in C} e^{s_j}$ the attention mass on $R$, and $o_S = \sum_{j \in S} e^{s_j} v_j / \sum_{j \in S} e^{s_j}$ the readout on nonempty $S \subseteq C$.

\begin{lemma}
\label{lem:dilution}
The head output deviates from $o_R$ by $\lVert o_C - o_R \rVert_2 = (1 - m_C)\lVert o_R - o_{C \setminus R} \rVert_2$. Whenever $R \subseteq C_K \subseteq C$, pruning $C$ to $C_K$ yields $m_{C_K} \ge m_C$. If $s_j \le s_{\mathrm{hi}}$ on $R$ and $s_j \ge s_{\mathrm{lo}}$ on $C \setminus R$, then $m_C \to 0$ as $\lvert C \rvert \to \infty$ with $\lvert R \rvert$ fixed.
\end{lemma}

\begin{proof}[Proof of Lemma~\ref{lem:dilution}]
For any nonempty subset $S \subseteq C$ of cached positions, define the partition function $Z_S = \sum_{j \in S} e^{s_j} > 0$ and the normalized subset readout $o_S = Z_S^{-1} \sum_{j \in S} e^{s_j} v_j$. Because $R$ and $C \setminus R$ are nonempty and partition $C$, we have $Z_C = Z_R + Z_{C \setminus R}$ and $m_C = Z_R / Z_C$, which yields the convex combination $o_C = m_C\, o_R + (1 - m_C)\, o_{C \setminus R}$. Subtracting $o_R$ from both sides gives $o_C - o_R = (1 - m_C)(o_{C \setminus R} - o_R)$, and taking Euclidean norms yields $\lVert o_C - o_R \rVert_2 = (1 - m_C)\lVert o_R - o_{C \setminus R} \rVert_2$, which is bounded above by $2(1 - m_C)\max_{j \in C}\lVert v_j \rVert_2$. Whenever $R \subseteq C_K \subseteq C$, positivity of $e^{s_j}$ implies $Z_R \le Z_{C_K} \le Z_C$ and therefore $m_{C_K} = Z_R / Z_{C_K} \ge Z_R / Z_C = m_C$, with strict inequality whenever $C \setminus C_K$ is nonempty. Finally, if $s_j \le s_{\mathrm{hi}}$ on $R$ and $s_j \ge s_{\mathrm{lo}}$ on $C \setminus R$, then $Z_R \le \lvert R \rvert e^{s_{\mathrm{hi}}}$ and $Z_{C \setminus R} \ge (\lvert C \rvert - \lvert R \rvert) e^{s_{\mathrm{lo}}}$, so
\begin{equation*}
  m_C \le \frac{\lvert R \rvert\, e^{s_{\mathrm{hi}}}}{\lvert R \rvert\, e^{s_{\mathrm{hi}}} + (\lvert C \rvert - \lvert R \rvert)\, e^{s_{\mathrm{lo}}}},
\end{equation*}
which converges to zero at rate $\mathcal{O}(\lvert R \rvert / \lvert C \rvert)$ as $\lvert C \rvert \to \infty$ with $\lvert R \rvert$ fixed.
\end{proof}

\begin{proposition}
\label{prop:compaction}
When the drafter cache is built over $C_K$ with compacted positions $\{\tilde{\pi}_j\}_{j \in C_K}$ and identical input target features on $C_K$, the drafter logits on $x_T$ equal its logits on $\tilde{x}_K$ for both single-layer chain or tree drafters and multi-layer block drafters.
\end{proposition}

\begin{proof}[Proof of Proposition~\ref{prop:compaction}]
Consider a feature-level drafter comprising $M \ge 1$ decoder layers, covering both $M = 1$ autoregressive chain or tree drafters~\citep{hivis2025,msd2025,li2025eagle3} and $M > 1$ parallel block drafters~\citep{dflash2026}. Let $J$ denote the ordered sequence of kept prompt rows in $C_K$ followed by the active draft tokens of the current cycle, and let $\tilde{J}$ denote the corresponding sequence of rows when the drafter runs on the shortened request $\tilde{x}_K$ formed solely by concatenating $C_K$ and appending the same draft tokens. At entry to layer $1$, each row $j \in J$ receives the same token embedding and the same input target feature as its counterpart in $\tilde{J}$, so the initial layer inputs $e_j^{(0)}$ coincide row by row. Under contiguous position re-indexing, every row $j \in J$ receives the exact rotary position $\tilde{\pi}_j$ assigned to $\tilde{J}$ under the drafter's native position scheme, whether 1D sequential rotary indices~\citep{su2024roformer}, cache-slot tree offsets, or 3D multimodal rotary coordinates. Consequently, all relative rotary phases together with causal, tree, or local sliding-window attention masks over $J$ coincide identically with those over $\tilde{J}$. By induction over layer $\ell = 1, \dots, M$, if the layer-input states $e_j^{(\ell-1)}$ agree across $J$ and $\tilde{J}$, then row-wise normalizations, linear projections, rotary-transformed queries and keys, attention weights over cached rows in $C_K$ and active draft rows, and row-wise feed-forward updates depend solely on $\{e_j^{(\ell-1)}, \tilde{\pi}_j\}_{j \in J}$, ensuring that $e_j^{(\ell)}$ also agrees identically. Because final normalization and logit projection act row by row after layer $M$, the drafter produces identical logits under turn-aware context compaction on $x_T$ and on $\tilde{x}_K$. For single-layer drafters with $M = 1$ under original uncompacted positions, each row's key and value depend only on its own input and position, so physical cache eviction of $C \setminus C_K$ also produces the exact same logits as masking $C \setminus C_K$ in attention while eliminating $\mathcal{O}(\lvert C \setminus C_K \rvert)$ memory reads per step.
\end{proof}

\subsection{Margin Preservation and Prediction Flip Bound}

Write $\delta = h_t - \bar{h}_t$ at a generated reply step, and let $\ell(u)$ be the frozen drafter logits at input feature $u$ with other inputs fixed, assumed locally $L$-Lipschitz from $\ell_2$ to $\ell_\infty$. Let $a = \arg\max_v \ell_v(\bar{h}_t)$ have clean top-2 margin $\gamma = \ell_a(\bar{h}_t) - \max_{b \neq a} \ell_b(\bar{h}_t) > 0$.

\begin{proposition}
\label{prop:margin}
If $2L\lVert \delta - r \rVert_2 < \gamma$, then $\arg\max_v \ell_v(h_t - r) = a$. Consequently, for every $\tau > 0$,
\begin{equation}
  \begin{aligned}
    &\Pr\bigl[\arg\max_v \ell_v(h_t - r) \neq a\bigr] \\
    &\quad \le \Pr[\gamma \le \tau]
    + \frac{4 L^2\, \mathbb{E}\lVert \delta - r \rVert_2^2}{\tau^2}.
  \end{aligned}
  \label{eq:margin-bound}
\end{equation}
\end{proposition}

\begin{proof}[Proof of Proposition~\ref{prop:margin}]
Write $\epsilon = \delta - r$ for the residual shift after rectification, so that the rectified feature equals $h_t - r = \bar{h}_t + \epsilon$. Because $\ell$ is locally $L$-Lipschitz from the Euclidean norm to the $\ell_\infty$ norm, $\lVert \ell(\bar{h}_t + \epsilon) - \ell(\bar{h}_t) \rVert_\infty \le L\lVert \epsilon \rVert_2$, so each coordinate changes by at most $L\lVert \epsilon \rVert_2$. Hence, for every vocabulary token $b \neq a$,
\begin{equation*}
  \begin{aligned}
    &\ell_a(\bar{h}_t + \epsilon) - \ell_b(\bar{h}_t + \epsilon) \\
    &\quad \ge \ell_a(\bar{h}_t) - \ell_b(\bar{h}_t)
      - 2\lVert \ell(\bar{h}_t + \epsilon) - \ell(\bar{h}_t) \rVert_\infty \\
    &\quad \ge \gamma - 2L\lVert \epsilon \rVert_2.
  \end{aligned}
\end{equation*}
Under the condition $2L\lVert \delta - r \rVert_2 < \gamma$, the right-hand side is strictly positive for all $b \neq a$, establishing $\arg\max_v \ell_v(h_t - r) = a$. Consequently, the top-1 token can differ from $a$ only when $\gamma \le 2L\lVert \epsilon \rVert_2$. For any threshold $\tau > 0$, this inequality implies either $\gamma \le \tau$ or $2L\lVert \epsilon \rVert_2 \ge \tau$. Applying Markov's inequality to $4L^2\lVert \epsilon \rVert_2^2 \ge \tau^2$ gives
\begin{equation*}
  \Pr\bigl[2L\lVert \epsilon \rVert_2 \ge \tau\bigr]
  \le \frac{4L^2\,\mathbb{E}\lVert \delta - r \rVert_2^2}{\tau^2},
\end{equation*}
and taking a union bound over the two events yields Equation~\eqref{eq:margin-bound}.
\end{proof}

Combining Proposition~\ref{prop:margin} with the target greedy token $y_t$, the rectified drafter disagrees with $y_t$ only if $a \neq y_t$ or $\arg\max_v \ell_v(h_t - r) \neq a$, which yields the upper bound $\Pr[\arg\max_v \ell_v(h_t - r) \neq y_t] \le \Pr[a \neq y_t] + \Pr[\arg\max_v \ell_v(h_t - r) \neq a]$. Proposition~\ref{prop:margin} analyzes a single drafted position locally with all other drafter inputs fixed; we do not estimate $L$ explicitly, and instead calibrate $r_\theta$ end-to-end across draft depths and block positions under cross-entropy as described in Section~\ref{sec:rectification}.

\subsection{Concave Saturation of Hidden-Image Attention Mass}

Consider one full-attention target head querying from the final prompt token when $n \ge 0$ past turns are omitted from $C_K$. Suppose each hidden turn contributes $m > 0$ visual tokens with characteristic pre-softmax score $s_I$ and $t > 0$ text tokens with characteristic score $s_X$, while the kept context $C_K$ contains $T_0 > 0$ tokens with characteristic score $s_X$. Writing $\alpha_I = m e^{s_I} > 0$ and $\beta_X = e^{s_X} > 0$, the head's softmax attention mass on hidden past image tokens is
\begin{equation*}
  \mu(n) = \frac{n\alpha_I}{n\alpha_I + (T_0 + n t)\beta_X}.
\end{equation*}
Differentiating $\mu(n)$ twice with respect to $n \ge 0$ gives
\begin{equation*}
  \begin{aligned}
    \mu'(n) &= \frac{\alpha_I\beta_X T_0}{\bigl(n(\alpha_I + t\beta_X) + T_0\beta_X\bigr)^2} > 0, \\
    \mu''(n) &= -\frac{2\alpha_I\beta_X T_0(\alpha_I + t\beta_X)}{\bigl(n(\alpha_I + t\beta_X) + T_0\beta_X\bigr)^3} < 0.
  \end{aligned}
\end{equation*}
Thus $\mu(0) = 0$, and $\mu(n)$ increases strictly monotonically and concavely with $n$, saturating toward $\lim_{n \to \infty} \mu(n) = \alpha_I / (\alpha_I + t\beta_X) < 1$. Because $\alpha_I$, $\beta_X$, $m$, and $T_0$ vary substantially across target layers, heads, and environments, reading the zero-anchored log-ratios directly from target prefill rather than assuming a fixed parametric function of turn index $n$ provides an exact, environment-agnostic signal $u$ (and RMS-normalized $z = u/\rho_u$) that vanishes identically when $n = 0$, guaranteeing exact gate shutoff $g(0) = g_0(0) = 0$ and $\tilde{h}_t \equiv h_t$ through the scalar envelope $\tanh(w^\top u)$.

\subsection{Exact Lossless Greedy Verification}

For any autoregressive chain, draft tree, or parallel block drafter whose visible cache, rotary positions, or input features are modified as a deterministic function of $x_T$ and previously committed tokens, greedy verification under the unmodified target model $p$ returns the exact autoregressive greedy sequence $y$. We verify this by induction over speculative cycles. Before cycle $1$, the committed prefix is empty. Suppose a cycle starts after committed prefix $y_{<t}$ with root token $y_{t-1}$, or the final prompt token when $t = 1$, and suppose the target model's full-context state, including both full-attention key-value caches and Gated DeltaNet conv and recurrent states on hybrid architectures such as Qwen3.5~\citep{qwen35_2026,yang2024gateddeltanet}, matches sequential evaluation on $(x_T, y_{<t})$. When a chain or block drafter proposes $(\hat{y}_t, \dots, \hat{y}_{t+B-1})$, the target model scores $(y_{t-1}, \hat{y}_t, \dots, \hat{y}_{t+B-1})$ in parallel under causal attention over full $x_T$~\citep{leviathan2023fast,chen2023accelerating,dflash2026}. Let $k \in \{0, \dots, B\}$ be the longest prefix length such that $\hat{y}_{t+j} = \arg\max_v p(v \mid x_T, y_{<t}, \hat{y}_{t:t+j})$ for every $0 \le j < k$. Inductively over $j$, each accepted token satisfies $\hat{y}_{t+j} = y_{t+j}$, and the target's bonus token at offset $k$ equals $\arg\max_v p(v \mid x_T, y_{<t+k}) = y_{t+k}$. For a draft tree~\citep{miao2024specinfer}, causal tree masks score every node identically to its root-to-node sequential path, so stepping greedily from the root along matching children commits the same prefix $y_{t:t+k}$ plus $y_{t+k}$. Whenever a proposal is partially rejected, cropping unaccepted key-value slots and restoring saved linear-attention states before advancing over the committed tokens restores the exact sequential target state after $y_{\le t+k}$. Because stopping criteria depend solely on committed tokens and the generation limit, output tokens and stop reasons match autoregressive decoding identically.

\renewcommand{\dbltopfraction}{0.82}
\renewcommand{\textfraction}{0.15}
\section{Additional Diagnostic Analyses}
\label{app:diag}

\begin{figure*}[t]
  \centering
  \includegraphics[width=0.95\textwidth]{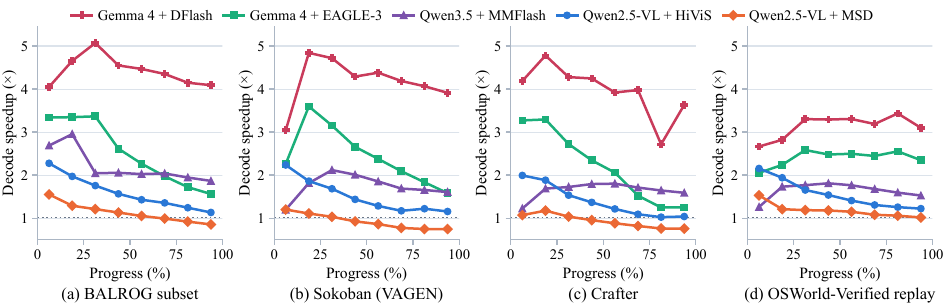}
  \caption{\textbf{Full per-benchmark decode speedup across agent trajectories.} Fifty held-out trajectories per model-benchmark pair span eight progress strata on (a) BALROG subset, (b) Sokoban in VAGEN, (c) Crafter, and (d) OSWorld-Verified replay, with 1.0$\times$ autoregressive parity dotted.}
  \label{fig:app-speedup-erosion}
\end{figure*}

\begin{figure*}[t]
  \centering
  \includegraphics[width=0.95\textwidth]{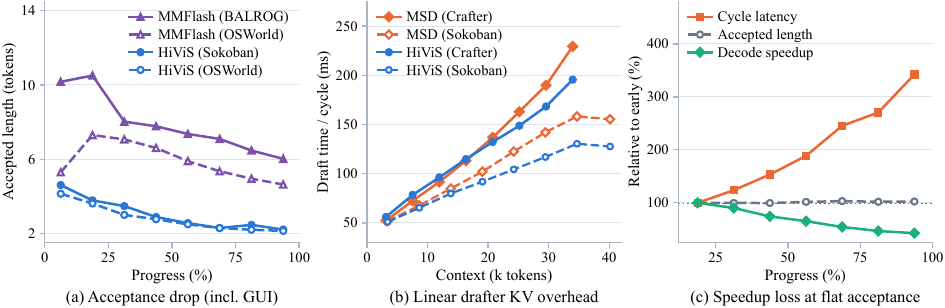}
  \caption{\textbf{Full three-panel dual latency and acceptance bottleneck analysis.} (a) Accepted length across strata for Qwen3.5-9B MMFlash and Qwen2.5-VL-7B HiViS, including non-repetitive OSWorld GUI reasoning. (b) Drafter forward time per cycle versus context length. (c) Gemma~4 12B EAGLE-3 cycle latency, accepted length, and decode speedup across three games indexed to stratum two.}
  \label{fig:app-dual-bottleneck}
\end{figure*}

\begin{figure*}[t]
  \centering
  \includegraphics[width=\textwidth]{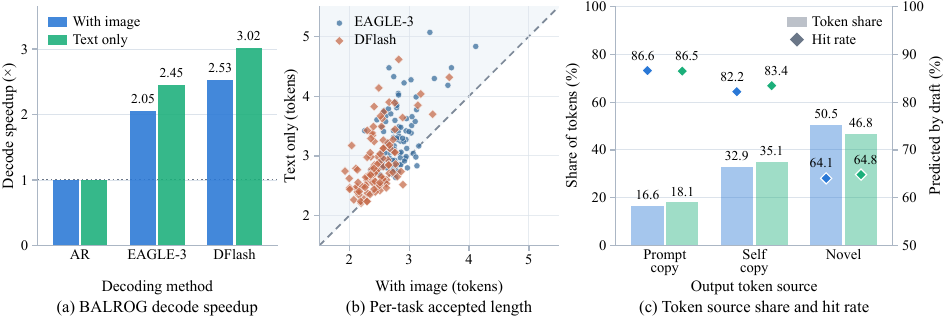}
  \caption{\textbf{Controlled image-removal diagnosis on BALROG with Gemma~4 12B.} (a) Decode speedup relative to autoregressive decoding across 1,048 paired turns with visual observations versus text only while keeping textual prompts identical. (b) Task-level mean accepted length with image versus text only across all 100 tasks, where points above the diagonal gain acceptance once images are removed. (c) Output token share on the left axis and EAGLE-3 draft hit rate on the right axis across prompt-copy, self-copy, and new screen-grounded tokens on the 896 turns where both conditions end with an end-of-sequence token.}
  \label{fig:app-image-ablation}
\end{figure*}

\begin{figure*}[t]
  \centering
  \includegraphics[width=\textwidth]{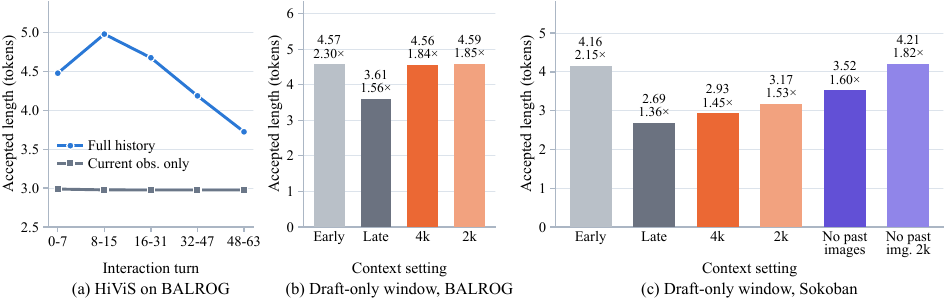}
  \caption{\textbf{Early position-window and past-image interventions with Qwen2.5-VL-7B and HiViS.} (a) Accepted length across BALROG turns under the full interaction history versus only the current observation. (b) Late-turn BALROG accepted length and decode speedup under fixed 4k and 2k draft attention windows retaining the first 1,024 positions plus the last 3,072 or 1,024 positions. (c) Late-turn Sokoban accepted length and decode speedup comparing fixed draft windows against removing past turn images.}
  \label{fig:app-window}
\end{figure*}

Figures~\ref{fig:app-speedup-erosion} and~\ref{fig:app-dual-bottleneck} expand the core phenomenon summary in Figure~\ref{fig:intro-teaser}b and Section~\ref{sec:find-erosion} across all four benchmarks and three target architectures. Across the individual games in Figure~\ref{fig:app-speedup-erosion}, Gemma~4 EAGLE-3 peaks in stratum two and then falls from 3.37$\times$ to 1.56$\times$ on BALROG, from 3.60$\times$ to 1.58$\times$ on Sokoban, and from 3.29$\times$ to 1.25$\times$ on Crafter; single-pass Gemma~4 DFlash declines from 5.07$\times$, 4.84$\times$, and 4.78$\times$ to 4.09$\times$, 3.91$\times$, and 3.63$\times$; and Qwen3.5 MMFlash drops from 2.95$\times$ to 1.87$\times$ on BALROG and from 2.12$\times$ to 1.61$\times$ on Sokoban. In Figure~\ref{fig:app-dual-bottleneck}, Sokoban HiViS accepted length drops from 4.60 to 2.20 and BALROG MMFlash drops from 10.51 to 6.02 alongside non-repetitive OSWorld-Verified, cross-turn prefix cache reuse shifts acceptance under 0.01 points, and on Gemma~4 EAGLE-3 across the three games accepted length remains at 100\%--103\% near 6.0 tokens while cycle latency reaches 343\% and cuts decode speedup by 57\% to 43\% of early speed.

We next isolate the single-turn baseline cost of visual grounding from the multi-turn history degradation studied in Section~\ref{sec:preliminaries}. On 100 BALROG episodes solved by Gemma~4 12B, we freeze all 1,051 turns and replay each request with and without images while preserving the system prompt and textual object observations word for word; excluding three turns with floating-point tie-breaking differences leaves 1,048 paired turns in which images occupy 1,931 of 2,571 input tokens per turn on average. As shown in Figure~\ref{fig:app-image-ablation}a and Figure~\ref{fig:app-image-ablation}b, removing images raises decode speedup by 19\% for both drafters, rising from 2.05$\times$ to 2.45$\times$ on EAGLE-3 and from 2.53$\times$ to 3.02$\times$ on DFlash, and lifts accepted length by 23\%, from 2.83 to 3.49 tokens on EAGLE-3 across 90 of 100 tasks and from 2.54 to 3.13 tokens on DFlash across 89 of 100 tasks; on the 896 turns where both conditions terminate at an end-of-sequence token, both drafters retain an 8\% speedup advantage without images. Partitioning output tokens on those 896 turns into prompt copies, earlier same-reply copies, and new tokens absent from text history in Figure~\ref{fig:app-image-ablation}c shows that EAGLE-3 predicts each category at nearly identical rates with and without images, achieving 86.6\% versus 86.5\% on prompt copies and 64.1\% versus 64.8\% on new tokens. Instead, visual input shifts the output mix toward screen descriptions, raising the share of new tokens from 46.8\% to 50.5\% and accounting for 48\% of the EAGLE-3 acceptance gap and 47\% of the DFlash gap through pixel-derived nouns such as ``image'' at 1,685 occurrences and ``triangle'' at 1,105 occurrences versus zero without images. Because this grounding shift is already present on turn one, it is orthogonal to trajectory-long history accumulation.

\begin{table*}[t]
\centering
\small
\setlength{\tabcolsep}{5.2pt}
\renewcommand{\arraystretch}{1.05}
\begin{tabular}{@{}lcccc@{}}
\toprule
\textbf{Context Regime and Intervention Variant} & \textbf{BALROG} & \textbf{VAGEN Sokoban} & \textbf{Crafter} & \textbf{OSWorld-Verified} \\
\midrule
\textit{Calibration-Validation Split: Requests / Scored Tokens} & 15 / 640 & 15 / 1,185 & 15 / 615 & 18 / 4,244 \\
\addlinespace[2pt]
\cmidrule(lr){1-5}
\addlinespace[1.5pt]
\multicolumn{5}{@{}l}{\textit{Full History; Past-Image Control, Unrectified Top-1 Agreement}} \\
Real past images & 94.4 & 80.3 & 76.9 & 75.8 \\
Equal-size gray past images & 94.7 & 79.6 & 77.9 & 76.8 \\
Past images removed & \textbf{94.8} & \textbf{85.5} & \textbf{81.3} & \textbf{81.7} \\
\addlinespace[2pt]
\cmidrule(lr){1-5}
\addlinespace[1.5pt]
\multicolumn{5}{@{}l}{\textit{Recent 2 Turns, Original Positions; Past-Image Control, Unrectified Top-1 Agreement}} \\
Real past images & 95.3 & 89.5 & 88.6 & 90.6 \\
Equal-size gray past images & 95.9 & 88.0 & 88.5 & 90.8 \\
Past images removed & \textbf{96.9} & 89.0 & \textbf{90.7} & \textbf{91.1} \\
\addlinespace[2pt]
\cmidrule(lr){1-5}
\addlinespace[1.5pt]
\multicolumn{5}{@{}l}{\textit{Full History; Position Re-indexing, Unrectified / Visually Rectified Top-1 Agreement}} \\
Original gapped positions & 94.4 / 94.5 & 80.3 / 82.8 & 76.9 / 77.9 & 75.8 / 77.5 \\
Hidden-image gaps closed & \textbf{95.0} / \textbf{95.0} & \textbf{83.6} / \textbf{86.1} & \textbf{80.0} / \textbf{80.8} & \textbf{83.0} / \textbf{84.4} \\
\addlinespace[2pt]
\cmidrule(lr){1-5}
\addlinespace[1.5pt]
\multicolumn{5}{@{}l}{\textit{Recent 2 Turns; Position Re-indexing, Unrectified / Visually Rectified Top-1 Agreement}} \\
Original gapped positions & 95.3 / 96.7 & 89.5 / 90.5 & 88.6 / 90.2 & 90.6 / 91.4 \\
Hidden-image gaps closed only & 95.9 / 96.7 & 89.6 / 91.5 & 87.6 / 90.1 & 91.5 / 91.8 \\
\rowcolor{gray!15}
Full contiguous re-indexing, \method{} & \textbf{96.4} / \textbf{98.8} & \textbf{90.9} / \textbf{92.7} & \textbf{91.5} / \textbf{93.3} & \textbf{92.4} / \textbf{92.9} \\
\bottomrule
\end{tabular}
\caption{\textbf{Formal offline past-image control and position-compaction matrix on Qwen2.5-VL-7B with HiViS.} Entries report token-weighted top-1 draft agreement in percent across 63 held-out calibration-validation requests totaling 6,684 scored reply tokens. Replacing real past images with equal-size gray images leaves full-history accuracy nearly unchanged while removing past image tokens yields large gains, and full contiguous position re-indexing under recent-2-turn pruning improves both unrectified and visually rectified agreement across all four benchmarks by an average of 2.01 percentage points.}
\label{tab:app-compaction}
\end{table*}

Figure~\ref{fig:app-window} documents our exploratory window interventions on Qwen2.5-VL-7B with HiViS that motivated the two-pillar design of \method{}. Replaying BALROG turns with only the current observation eliminates the 18.5\% early-to-late drop in accepted length observed under full history, changing by just $-0.3\%$ as full-history inputs grow from 1.2k to 13k tokens, as shown in Figure~\ref{fig:app-window}a. Restricting draft attention on late BALROG turns to the first 1,024 and most recent 3,072 positions restores accepted length from 3.61 to 4.56 against an early-turn level of 4.57 and lifts decode speedup from 1.56$\times$ to 1.84$\times$ in Figure~\ref{fig:app-window}b, although attention masking without physical cache pruning leaves verification and cache overhead intact. On Sokoban, where each image adds 196 visual tokens and late turns accumulate roughly 6k image tokens, a 2k draft window recovers less than half of the acceptance loss, rising from 2.69 to 3.17 versus 4.16 in early turns in Figure~\ref{fig:app-window}c, whereas removing past images from the target input on the 155 of 160 token-identical replies restores accepted length to 4.21 when combined with the 2k window.

Table~\ref{tab:app-compaction} reports the complete formal offline measurements supporting Sections~\ref{sec:find-dilution} and~\ref{sec:find-shift} across all 63 validation requests and 6,684 scored tokens. Under full history, replacing real past screenshots with uniform gray images of identical resolution keeps top-1 agreement within one percentage point across benchmarks, such as 80.3\% versus 79.6\% on Sokoban and 75.8\% versus 76.8\% on OSWorld-Verified, whereas removing past image tokens raises agreement by 4.4 to 5.9 percentage points on Sokoban, Crafter, and OSWorld-Verified. Closing hidden-image rotary position gaps under full history already improves unrectified top-1 accuracy by 0.6 points on BALROG, 3.4 points on Sokoban, 3.1 points on Crafter, and 7.2 points on OSWorld-Verified. Under recent-2-turn pruning, closing only hidden-image gaps while leaving the dropped-turn gap open underperforms on Crafter at 87.6\% versus 88.6\%, whereas full contiguous position re-indexing, which assigns consecutive indices as if all hidden images and pruned turns never occurred, consistently improves every benchmark by 1.1 to 2.9 percentage points without rectification and by 1.5 to 3.1 percentage points with rectification, averaging a 2.01 percentage point gain across all eight unrectified and rectified comparisons.

\section{Experimental Setup, Prompts, and Implementation Details}
\label{app:setup}

\begin{table*}[t]
\centering
\small
\setlength{\tabcolsep}{5pt}
\renewcommand{\arraystretch}{1.12}
\begin{tabular}{@{}>{\raggedright\arraybackslash}p{0.18\textwidth}p{0.37\textwidth}p{0.38\textwidth}@{}}
\toprule
\textbf{Benchmark} & \textbf{System Scope and Per-Turn Observation} & \textbf{Visible Reasoning and Action Format} \\
\midrule
BALROG subset~\citep{paglieri2024balrog} &
\begin{minipage}[t]{\linewidth}\raggedright
Covers BabyAI goto, pickup, and open tasks, Baba Is AI goto-win and make-win rule puzzles, and MiniHack CorridorBattle-Dark up to 64 turns. Each user turn provides the public mission, environment rules, the current rendered RGB tile observation, and textual object descriptions while retaining all prior screenshots and replies.
\end{minipage} &
\begin{minipage}[t]{\linewidth}\raggedright
Begin with ``Explanation:'' followed by a nonempty analysis of the current state and mission progress containing no control markers, then conclude on the final line with a single whitelisted environment command enclosed between ``<|FINAL|>'' and ``<|END|>'' with no trailing text.
\end{minipage} \\
\addlinespace[4pt]
\cmidrule(lr){1-3}
\addlinespace[3pt]
VAGEN Sokoban~\citep{wang2025vagen} &
\begin{minipage}[t]{\linewidth}\raggedright
Uses $6 \times 6$ single-box solvable grids with shortest solutions of 5 to 9 moves, rendered at $96 \times 96$ pixels and upscaled nearest-neighbor to $384 \times 384$ without exposing internal coordinates or solver paths. Each turn supplies the color legend for the green player, yellow-brown crate, red-outlined target, brown brick walls, and black floor, feedback on whether the prior move stepped, pushed, or hit an obstacle, and the current screenshot.
\end{minipage} &
\begin{minipage}[t]{\linewidth}\raggedright
Begin with ``Explanation:'' describing the player, crate, target, and surrounding walls while accounting for preceding move feedback and avoiding unrecoverable corners, then conclude with one cardinal move formatted as ``<|FINAL|>up<|END|>'', ``<|FINAL|>down<|END|>'', ``<|FINAL|>left<|END|>'', or ``<|FINAL|>right<|END|>''.
\end{minipage} \\
\addlinespace[4pt]
\cmidrule(lr){1-3}
\addlinespace[3pt]
Crafter~\citep{hafner2022crafter} &
\begin{minipage}[t]{\linewidth}\raggedright
Runs open-world survival episodes up to 64 turns through the BALROG language wrapper over $64 \times 64$ procedural worlds. Each turn presents survival rules, inventory and health status text, and the current local top-down viewport image alongside the full interaction history.
\end{minipage} &
\begin{minipage}[t]{\linewidth}\raggedright
Begin with ``Explanation:'' justifying resource gathering, crafting, or hazard avoidance from the current viewport and status, then conclude with exactly one legal survival command wrapped between ``<|FINAL|>'' and ``<|END|>'' with no text afterward.
\end{minipage} \\
\addlinespace[4pt]
\cmidrule(lr){1-3}
\addlinespace[3pt]
OSWorld-Verified replay~\citep{xie2024osworld} &
\begin{minipage}[t]{\linewidth}\raggedright
Replays recorded 1080p Ubuntu desktop trajectories up to 50 steps across ten application domains. Screen coordinates are normalized from 0 to 1000 along horizontal and vertical axes across ten desktop action primitives: left click, double click, right click, drag, type text, hotkey press, directional scroll, wait, done, and fail. Each user turn supplies the task instruction and current step screenshot.
\end{minipage} &
\begin{minipage}[t]{\linewidth}\raggedright
Write three labeled visible sections before acting, namely ``Observation:'' detailing active windows, menus, and screen changes, ``Progress:'' summarizing completed and remaining subtasks, and ``Reasoning:'' comparing candidate actions and target coordinates, totaling at least 200 words before ending with one desktop command inside ``<|FINAL|>'' and ``<|END|>''.
\end{minipage} \\
\bottomrule
\end{tabular}
\caption{\textbf{Benchmark task structure, multimodal observations, and prompt formatting across all four evaluation environments.} All models receive identical environment instructions and generate visible reasoning before the terminal action marker so every reasoning and action token enters speculative verification and exact-match checks.}
\label{tab:app-prompts}
\end{table*}

We evaluate three target architectures paired with seven open-weight feature-level drafters on dual NVIDIA A40 46GB PCIe GPUs. First, Qwen2.5-VL-7B-Instruct~\citep{bai2025qwen25vl} at revision cc59489 is paired with HiViS~\citep{hivis2025} at revision 6dd8717 and MSD~\citep{msd2025} from the MMSpec release~\citep{mmspec2026} at revision 20715f9. Both configurations run across a two-GPU layer split, bounding vision memory via per-image encoding and causal prefill chunking that never splits an image span; each single-layer drafter constructs dynamic 59-node candidate trees up to depth 6 with top-10 branching per step. Second, Gemma~4 12B~\citep{gemma2025} at revision 707f0a3, which interleaves 1,024-token sliding-window attention with eight global full-attention layers over a 262,144-token vocabulary, is paired with EAGLE-3~\citep{li2025eagle3} at revision 0bc24c3 using a 7-token draft budget and DFlash~\citep{dflash2026} at revision 7490ce6 using a 7-token parallel block budget. Gemma~4 uses memory-efficient scaled dot-product attention, sharing the frozen target token embedding table across both drafters and placing the vision encoder, embeddings, output head, drafters, and target layers 0 through 23 on GPU 0 and target layers 24 through 47 on GPU 1. Third, Qwen3.5-9B~\citep{qwen35_2026}, which stacks eight hybrid blocks of three Gated DeltaNet linear-attention layers~\citep{yang2024gateddeltanet} and one gated full-attention layer over a 248,320-token vocabulary with native thinking disabled, is paired with a 7-token chain EAGLE-3 drafter at revision 714ce5f, a 6-layer 15-token DFlash block drafter containing five 4,096-token sliding-window layers and one full-attention layer, and a 5-layer 15-token full-attention MMFlash block drafter at revision d41c280. Qwen3.5-9B places vision, embeddings, output head, and drafters on GPU 0 and all 32 target layers on GPU 1, and snapshots the recurrent states of all 24 Gated DeltaNet layers prior to each verification step so rejected draft tokens roll back cleanly without state contamination. An earlier exploration group pairing Qwen3-VL-8B-Instruct at revision 0c351dd with a 59-node EAGLE-3 drafter at revision 6aa70d2 is archived in Appendix~\ref{app:extended}.

Each model-benchmark cell evaluates 50 held-out self-generated episodes strictly disjoint by task identifier, map layout, and environment seed from all screening and rectifier calibration splits. Game episodes run up to 64 turns on BALROG~\citep{paglieri2024balrog}, VAGEN Sokoban~\citep{wang2025vagen}, and Crafter~\citep{hafner2022crafter}, while OSWorld-Verified replay~\citep{xie2024osworld} runs up to 50 desktop steps, with greedy decoding at temperature zero, an 8,192-token output cap, and a 65,536-token context ceiling; BALROG candidate queues cycle through five BabyAI tasks, two Baba Is AI tasks, and MiniHack CorridorBattle-Dark so late-turn prompts plus reserved output budget stay within 65,535 positions. Every held-out trajectory of length $T$ is partitioned into eight equal-progress strata and evaluated at each stratum midpoint, producing 400 frozen requests per benchmark weighted by $T/8$. On each physical GPU pair, all compared methods warm up and then execute from cold prompts in request-rotated order; decode latency begins once target prefill emits the first output token, and end-to-end model latency sums visual encoding, target prefill, and decoding while excluding disk image loading.

\textcolor{myblue}{\textbf{Visually Gated Feature Rectification}} uses low-rank dimension 64 across all models, introducing 0.47M trainable parameters at hidden size $d = 3,584$ on Qwen2.5-VL-7B, 0.50M parameters at $d = 3,840$ on Gemma~4 12B, and 0.53M parameters at $d = 4,096$ on Qwen3.5-9B. During target prefill, we sum attention weights of the final prompt query row over hidden past image tokens and separately over hidden past text tokens across all 28 decoder layers on Qwen2.5-VL-7B and across the eight full-attention layers on Gemma~4 12B and Qwen3.5-9B, apply $\log(\text{mass} + 10^{-4})$, and standardize using calibration training statistics; when zero history tokens are hidden, raw attention mass equals zero identically. On Qwen2.5-VL-7B, the rectifier acts on last-layer target features at generated reply positions for both HiViS and MSD; on EAGLE-3 drafters it acts after the multi-layer feature fusion projection; and on DFlash and MMFlash block drafters it acts after the normalized target context projection. Keeping all target and drafter weights frozen under the compacted $K = 2$ context, we optimize $U$, $V$, $W$, $b$, $w_0$, $b_0$, and $c$ with $U$ and $c$ initialized to zero using AdamW at learning rate $10^{-3}$, batch size 8, and random seed 0. Calibration uses 189 to 192 training requests and 48 to 63 validation requests sampled across all four benchmarks for 20 epochs on Qwen2.5-VL-7B and Gemma~4 12B and 4 epochs on Qwen3.5-9B, minimizing joint cross-entropy across teacher-forced chain depths 1 through 6 on Qwen2.5-VL-7B, chain depths or block positions 1 through 7 on Gemma~4 12B, and chain depth 7 or block positions 1 through 15 on Qwen3.5-9B; selecting the checkpoint with highest macro-average validation acceptance takes roughly 15 minutes on a single NVIDIA A40 GPU. The prompts governing trajectory collection and frozen-request evaluation across all four benchmarks are summarized in Table~\ref{tab:app-prompts}.

\section{Extended Results, Subsets, and Horizon Matrices}
\label{app:extended}

\begin{figure*}[t]
  \centering
  \includegraphics[width=\textwidth]{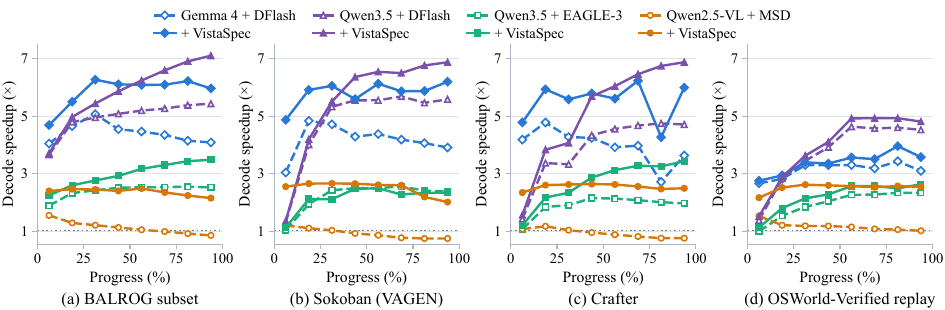}
  \caption{\textbf{Trajectory decode speedup across eight progress strata for the remaining four drafter configurations.} Dashed curves with open markers show native full-history drafting and solid curves with filled markers show \method{} at default $K = 2$ on (a) BALROG, (b) VAGEN Sokoban, (c) Crafter, and (d) OSWorld-Verified for Gemma~4 12B with DFlash, Qwen3.5-9B with DFlash and EAGLE-3, and Qwen2.5-VL-7B with MSD.}
  \label{fig:app-turn-curves}
\end{figure*}

Figure~\ref{fig:app-turn-curves} complements Figure~\ref{fig:turn-curve} by plotting the eight-stratum trajectory decode speedup curves for the remaining four drafter configurations. On Qwen2.5-VL-7B with MSD, native full-history drafting degrades steadily and drops below autoregressive parity in the second half of BALROG, Sokoban, and Crafter, ending at 0.75$\times$ to 0.85$\times$ in the final stratum, whereas \method{} maintains 2.02$\times$ to 2.54$\times$ through turn 60. On Gemma~4 12B with DFlash, \method{} eliminates the 19\% to 24\% mid-to-late speedup erosion across all three game benchmarks and climbs above 6.0$\times$ in late strata once per-cycle draft cache scanning is bounded. On Qwen3.5-9B, \method{} raises late-stratum decode speedup on EAGLE-3 across BALROG, Crafter, and OSWorld-Verified while exhibiting the expected $K = 2$ medium-range repeat trade-off on Sokoban analyzed in Section~\ref{sec:horizon}.

\begin{table*}[t]
\centering
\small
\setlength{\tabcolsep}{4.8pt}
\renewcommand{\arraystretch}{0.94}
\begin{tabular}{@{}lcccc@{}}
\toprule
\textbf{Target Model and Method} & \textbf{BALROG} & \textbf{VAGEN Sokoban} & \textbf{Crafter} & \textbf{OSWorld-Verified} \\
\midrule
\multicolumn{5}{@{}l}{\textit{Qwen2.5-VL-7B; Mean Input / Output Tokens: 13,238 / 69.2, 21,694 / 85.1, 18,563 / 47.3, 16,380 / 234.3}} \\
Autoregressive decoding, decode tok/s & 1.00$\times$ / 8.84 & 1.00$\times$ / 6.67 & 1.00$\times$ / 7.76 & 1.00$\times$ / 8.22 \\
HiViS & 1.42$\times$ / 1.07$\times$ & 1.31$\times$ / 1.05$\times$ & 1.22$\times$ / 1.03$\times$ & 1.42$\times$ / 1.17$\times$ \\
\rowcolor{gray!15}
HiViS + \method{} & \textbf{2.65$\times$ / 1.18$\times$} & \textbf{2.60$\times$ / 1.17$\times$} & \textbf{2.65$\times$ / 1.11$\times$} & \textbf{2.69$\times$ / 1.43$\times$} \\
MSD & 1.03$\times$ / 1.01$\times$ & 0.83$\times$ / 0.96$\times$ & 0.87$\times$ / 0.98$\times$ & 1.13$\times$ / 1.06$\times$ \\
\rowcolor{gray!15}
MSD + \method{} & \textbf{2.34$\times$ / 1.17$\times$} & \textbf{2.35$\times$ / 1.15$\times$} & \textbf{2.54$\times$ / 1.11$\times$} & \textbf{2.53$\times$ / 1.41$\times$} \\
\addlinespace[2pt]
\cmidrule(lr){1-5}
\addlinespace[1.5pt]
\multicolumn{5}{@{}l}{\textit{Gemma~4 12B; Mean Input / Output Tokens: 21,100 / 56.5, 23,834 / 70.5, 26,454 / 54.8, 18,083 / 360.7}} \\
Autoregressive decoding, decode tok/s & 1.00$\times$ / 11.90 & 1.00$\times$ / 11.49 & 1.00$\times$ / 11.30 & 1.00$\times$ / 11.87 \\
EAGLE-3 & 2.25$\times$ / 1.06$\times$ & 2.23$\times$ / 1.06$\times$ & 1.84$\times$ / 1.03$\times$ & 2.40$\times$ / 1.40$\times$ \\
\rowcolor{gray!15}
EAGLE-3 + \method{} & \textbf{4.54$\times$ / 1.08$\times$} & \textbf{4.42$\times$ / 1.09$\times$} & \textbf{4.27$\times$ / 1.05$\times$} & \textbf{2.81$\times$ / 1.47$\times$} \\
DFlash & 4.39$\times$ / 1.08$\times$ & 4.10$\times$ / 1.09$\times$ & 3.79$\times$ / 1.05$\times$ & 3.14$\times$ / 1.51$\times$ \\
\rowcolor{gray!15}
DFlash + \method{} & \textbf{5.87$\times$ / 1.09$\times$} & \textbf{5.80$\times$ / 1.10$\times$} & \textbf{5.42$\times$ / 1.06$\times$} & \textbf{3.38$\times$ / 1.54$\times$} \\
\addlinespace[2pt]
\cmidrule(lr){1-5}
\addlinespace[1.5pt]
\multicolumn{5}{@{}l}{\textit{Qwen3.5-9B; Mean Input / Output Tokens: 11,478 / 96.0, 22,346 / 142.1, 20,094 / 90.1, 16,731 / 311.2}} \\
Autoregressive decoding, decode tok/s & 1.00$\times$ / 11.68 & 1.00$\times$ / 9.01 & 1.00$\times$ / 9.73 & 1.00$\times$ / 10.36 \\
EAGLE-3 & 2.42$\times$ / 1.28$\times$ & \textbf{2.18$\times$ / 1.23$\times$} & 1.89$\times$ / 1.14$\times$ & 1.92$\times$ / 1.38$\times$ \\
\rowcolor{gray!15}
EAGLE-3 + \method{} & \textbf{3.00$\times$ / 1.30$\times$} & 2.14$\times$ / 1.19$\times$ & \textbf{2.64$\times$ / 1.17$\times$} & \textbf{2.17$\times$ / 1.41$\times$} \\
DFlash & 4.99$\times$ / \textbf{1.42$\times$} & 4.34$\times$ / \textbf{1.36$\times$} & 3.69$\times$ / \textbf{1.24$\times$} & 3.50$\times$ / \textbf{1.70$\times$} \\
\rowcolor{gray!15}
DFlash + \method{} & \textbf{5.81$\times$} / 1.41$\times$ & \textbf{4.86$\times$} / 1.34$\times$ & \textbf{4.67$\times$} / 1.23$\times$ & \textbf{3.72$\times$} / 1.68$\times$ \\
MMFlash & 2.11$\times$ / 1.24$\times$ & 1.70$\times$ / 1.16$\times$ & 1.65$\times$ / 1.11$\times$ & 1.63$\times$ / 1.29$\times$ \\
\rowcolor{gray!15}
MMFlash + \method{} & \textbf{5.04$\times$ / 1.39$\times$} & \textbf{2.56$\times$ / 1.23$\times$} & \textbf{3.94$\times$ / 1.21$\times$} & \textbf{3.18$\times$ / 1.61$\times$} \\
\bottomrule
\end{tabular}
\caption{\textbf{Decode speedup, cold-prompt end-to-end model speedup, and trajectory token lengths across all three target models and four benchmarks.} Speculative rows report trajectory-weighted decode speedup followed by cold-prompt end-to-end model speedup summing visual encoding, full-history prefill, and decoding across 50 held-out trajectories and 400 requests per cell; autoregressive rows list 1.00$\times$ baseline speedup and decode throughput in tokens per second.}
\label{tab:app-e2e}
\end{table*}

Table~\ref{tab:app-e2e} reports cold-prompt end-to-end model speedups alongside mean input and output token counts for all 28 model-drafter-benchmark cells in Table~\ref{tab:main}. Because every request recomputes visual encoding and full-history target prefill from scratch over 11.5k to 26.5k input tokens while generating 47 to 96 output tokens on game benchmarks, cold-prompt prefill accounts for over 85\% of total wall-clock time on short-reply games and compresses end-to-end ratios toward 1.05$\times$ to 1.42$\times$. On OSWorld-Verified, where visible desktop reasoning extends average replies to 234 through 361 tokens per turn, decoding occupies a much larger share of total model latency and \method{} delivers cold-prompt end-to-end speedups of 1.40$\times$ to 1.43$\times$ on Qwen2.5-VL-7B, 1.45$\times$ to 1.52$\times$ on Gemma~4 12B, and 1.44$\times$ to 1.73$\times$ on Qwen3.5-9B.

\begin{table*}[t]
\centering
\small
\setlength{\tabcolsep}{4.8pt}
\renewcommand{\arraystretch}{1.05}
\begin{tabular}{@{}lcccc@{}}
\toprule
\textbf{Subset or Archived Evaluation Group} & \textbf{BALROG} & \textbf{VAGEN Sokoban} & \textbf{Crafter} & \textbf{OSWorld-Verified} \\
\midrule
\multicolumn{5}{@{}l}{\textit{Qwen2.5-VL-7B + MSD within Declared 32,768-Position Limit; In-Limit Requests: 365, 305, 353, 389 of 400}} \\
MSD, in-limit requests & 2.44 / 1.20$\times$ & 1.64 / 0.91$\times$ & 1.74 / 0.90$\times$ & 2.00 / 1.14$\times$ \\
\rowcolor{gray!15}
MSD + \method{}, in-limit requests & \textbf{5.17 / 2.54$\times$} & \textbf{5.32 / 2.62$\times$} & \textbf{5.33 / 2.56$\times$} & \textbf{4.90 / 2.53$\times$} \\

\addlinespace[2pt]
\cmidrule(lr){1-5}
\addlinespace[1.5pt]
\multicolumn{5}{@{}l}{\textit{Archived Qwen3-VL-8B-Instruct; 50 Tasks / 400 Requests per Game, 1,200 of 1,200 Token-Identical}} \\
Autoregressive decoding, decode tok/s & $-$ / 14.02 & $-$ / 13.21 & $-$ / 13.54 & $-$ \\
EAGLE-3, community checkpoint & 3.61 / 1.14$\times$ & 3.33 / 0.99$\times$ & 2.56 / 0.85$\times$ & $-$ \\
\rowcolor{gray!15}
EAGLE-3 + \method{} & \textbf{4.62 / 1.81$\times$} & \textbf{4.96 / 1.80$\times$} & \textbf{4.46 / 1.72$\times$} & $-$ \\
\bottomrule
\end{tabular}
\caption{\textbf{Subset audit for MSD position limits and archived Qwen3-VL-8B 50-task evaluation.} Speculative cells report trajectory-weighted accepted length followed by decode speedup; Qwen3-VL-8B autoregressive cells report baseline decode throughput in tokens per second, and $-$ indicates that OSWorld-Verified was not collected on the archived model.}
\label{tab:app-subsets}
\end{table*}

Table~\ref{tab:app-subsets} verifies that our conclusions hold across two additional controlled audits. First, MSD declares a 32,768-position training limit, which late-turn prompts plus reserved generation budgets exceed on 8.8\% of weighted requests on BALROG, 23.9\% on Sokoban, 11.8\% on Crafter, and 2.8\% on OSWorld-Verified; restricting evaluation strictly to in-limit requests leaves native MSD below autoregressive speed on Sokoban at 0.91$\times$ and Crafter at 0.90$\times$, whereas \method{} reaches 2.53$\times$ to 2.62$\times$ across all four benchmarks. Second, on our archived 50-task evaluation of Qwen3-VL-8B-Instruct with EAGLE-3, where all 1,200 comparisons match autoregressive outputs token for token, native EAGLE-3 drops from 2.39$\times$ in stratum 1 to 0.52$\times$--0.73$\times$ in stratum 8 and averages 0.85$\times$--1.14$\times$ whole-trajectory decode speedup, whereas \method{} restores decode speedup to 1.72$\times$--1.81$\times$ and accelerates all 50 tasks on every benchmark.

\begin{table*}[t]
\centering
\footnotesize
\setlength{\tabcolsep}{2.4pt}
\renewcommand{\arraystretch}{1.05}
\begin{tabular}{@{}llcccc@{}}
\toprule
\textbf{Benchmark} & \textbf{Training Pool} & \textbf{Native HiViS} & \textbf{Compaction} & \textbf{\fcell{Zero-Shot LOBO}} & \textbf{\fcell{In-Pool \method{}}} \\
\midrule
\multicolumn{6}{@{}l}{\textit{Four-Fold Leave-One-Benchmark-Out Generalization, Qwen2.5-VL-7B, 760 of 760 Token-Identical}} \\
BALROG, 192 req. & Sokoban, Crafter, OSWorld & 4.39 / 1.89$\times$ & 5.07 / 2.57$\times$ & \fcell{5.56 / 2.77$\times$} & \fcell{\textbf{5.60 / 2.78$\times$}} \\
Sokoban, 192 req. & BALROG, Crafter, OSWorld & 2.74 / 1.29$\times$ & 3.98 / 2.04$\times$ & \fcell{5.03 / 2.46$\times$} & \fcell{\textbf{5.27 / 2.55$\times$}} \\
Crafter, 192 req. & BALROG, Sokoban, OSWorld & 2.98 / 1.23$\times$ & 4.64 / 2.32$\times$ & \fcell{5.46 / 2.63$\times$} & \fcell{\textbf{5.54 / 2.67$\times$}} \\
OSWorld, 184 req. & BALROG, Sokoban, Crafter & 2.74 / 1.43$\times$ & 4.84 / 2.50$\times$ & \fcell{4.83 / 2.50$\times$} & \fcell{\textbf{5.23 / 2.68$\times$}} \\
\addlinespace[2pt]
\cmidrule(lr){1-6}
\addlinespace[1.5pt]
\multicolumn{6}{@{}l}{\textit{Single-Turn Zero-History Safety, Qwen2.5-VL-7B, 200 of 200 Token-Identical, 0.0 Hidden Mass}} \\
\textbf{Static VQA Split} & \textbf{AR Decode} & \textbf{Native HiViS} & \textbf{Compaction} & \textbf{Zero-Shot LOBO} & \textbf{\fcell{Full \method{}}} \\
\cmidrule(lr){1-6}
ScienceQA, 89\% acc. & 18.89 tok/s & 2.81 / 1.64$\times$ & \textbf{2.84 / 1.66$\times$} & $-$ & \fcell{\textbf{2.84 / 1.66$\times$}} \\
AI2D, 81\% acc. & 18.71 tok/s & 2.68 / 1.59$\times$ & \textbf{2.71 / 1.60$\times$} & $-$ & \fcell{\textbf{2.71 / 1.60$\times$}} \\
Pooled, 85\% acc. & 18.76 tok/s & 2.74 / 1.61$\times$ & \textbf{2.77 / 1.63$\times$} & $-$ & \fcell{\textbf{2.77 / 1.63$\times$}} \\
\bottomrule
\end{tabular}
\caption{\textbf{Exact numerical results for four-fold leave-one-benchmark-out generalization and single-turn zero-history safety on Qwen2.5-VL-7B with HiViS.} Speculative entries list accepted length followed by decode speedup across 760 held-out multi-turn agent requests in the upper block and 200 single-turn visual question answering requests in the lower block, accompanying Figure~\ref{fig:rectifier-lobo}b.}
\label{tab:app-lobo}
\end{table*}

\begin{table*}[t]
\centering
\footnotesize
\setlength{\tabcolsep}{3.0pt}
\renewcommand{\arraystretch}{1.04}
\begin{tabular}{@{}lcccccc@{}}
\toprule
 & \multicolumn{3}{c}{\textbf{All Frozen Requests, 400 req.}} & \multicolumn{3}{c}{\textbf{Repeat Distance $\le$ 2 Turns, 225 req.}} \\
\cmidrule(lr){2-4} \cmidrule(lr){5-7}
\textbf{Qwen3.5-9B Variant} & \textbf{EAGLE-3} & \textbf{DFlash} & \textbf{MMFlash} & \textbf{EAGLE-3} & \textbf{DFlash} & \textbf{MMFlash} \\
\midrule
Native drafter, full history & 5.50 / 2.18$\times$ & \textbf{11.51} / 4.34$\times$ & 5.77 / 1.70$\times$ & 6.04 / 2.40$\times$ & \textbf{13.65} / 5.31$\times$ & 6.52 / 1.88$\times$ \\
+ Pruning, $K=2$, gapped & 4.17 / 1.75$\times$ & 7.64 / 2.83$\times$ & 6.33 / 2.29$\times$ & 5.66 / 2.76$\times$ & 13.14 / 6.16$\times$ & 10.98 / 4.41$\times$ \\
+ Compaction, $K=2$ & 4.20 / 1.83$\times$ & 7.46 / 2.75$\times$ & 6.48 / 2.37$\times$ & 5.69 / 2.91$\times$ & 12.98 / 6.06$\times$ & 11.70 / 4.94$\times$ \\
\rowcolor{gray!15}
+ Full \method{}, $K=2$ & 4.59 / 2.14$\times$ & 7.55 / 2.89$\times$ & 6.66 / 2.56$\times$ & 6.19 / 3.45$\times$ & 13.25 / 6.32$\times$ & \textbf{12.58 / 5.72$\times$} \\
+ Compaction, $K=4$ & 5.35 / 2.59$\times$ & 11.22 / 4.83$\times$ & 9.40 / 3.54$\times$ & 5.99 / 3.17$\times$ & 13.54 / 6.52$\times$ & 11.52 / 4.78$\times$ \\
\rowcolor{gray!15}
+ Full \method{}, $K=4$ & 5.61 / \textbf{2.89$\times$} & 11.14 / 4.80$\times$ & \textbf{9.86 / 3.85$\times$} & 6.26 / \textbf{3.48$\times$} & 13.51 / \textbf{6.53$\times$} & 12.49 / 5.40$\times$ \\
+ Compaction, $K=8$ & 5.52 / 2.69$\times$ & 11.49 / \textbf{4.94$\times$} & 7.89 / 2.61$\times$ & 6.10 / 3.20$\times$ & 13.60 / 6.45$\times$ & 9.23 / 3.11$\times$ \\
\rowcolor{gray!15}
+ Full \method{}, $K=8$ & \textbf{5.67 / 2.89$\times$} & 11.31 / 4.86$\times$ & 8.18 / 2.75$\times$ & \textbf{6.27} / 3.41$\times$ & 13.48 / 6.36$\times$ & 9.86 / 3.33$\times$ \\
+ Compaction, $K=16$ & 5.59 / 2.63$\times$ & 11.50 / 4.77$\times$ & 7.07 / 2.23$\times$ & 6.14 / 3.07$\times$ & 13.62 / 6.14$\times$ & 8.01 / 2.52$\times$ \\
\rowcolor{gray!15}
+ Full \method{}, $K=16$ & 5.65 / 2.75$\times$ & 11.39 / 4.74$\times$ & 6.99 / 2.27$\times$ & 6.21 / 3.16$\times$ & 13.55 / 6.10$\times$ & 7.97 / 2.55$\times$ \\
\addlinespace[3pt]
\midrule
 & \multicolumn{3}{c}{\textbf{Repeat Distance 3--7 Turns, 135 req.}} & \multicolumn{3}{c}{\textbf{No Exact Historical Match, 40 req.}} \\
\cmidrule(lr){2-4} \cmidrule(lr){5-7}
\textbf{Qwen3.5-9B Variant} & \textbf{EAGLE-3} & \textbf{DFlash} & \textbf{MMFlash} & \textbf{EAGLE-3} & \textbf{DFlash} & \textbf{MMFlash} \\
\midrule
Native drafter, full history & 5.82 / 2.36$\times$ & \textbf{13.36} / 5.23$\times$ & 5.28 / 1.62$\times$ & 3.24 / 0.99$\times$ & \textbf{4.82 / 1.24$\times$} & 4.36 / \textbf{1.14$\times$} \\
+ Pruning, $K=2$, gapped & 3.06 / 1.27$\times$ & 4.97 / 1.81$\times$ & 3.92 / 1.51$\times$ & 3.11 / 0.93$\times$ & 4.61 / 1.20$\times$ & 4.24 / 1.11$\times$ \\
+ Compaction, $K=2$ & 3.08 / 1.32$\times$ & 4.75 / 1.75$\times$ & 3.91 / 1.51$\times$ & 3.13 / 0.97$\times$ & 4.66 / 1.21$\times$ & 4.29 / 1.12$\times$ \\
\rowcolor{gray!15}
+ Full \method{}, $K=2$ & 3.44 / 1.55$\times$ & 4.84 / 1.85$\times$ & 3.97 / 1.60$\times$ & \textbf{3.30 / 1.08$\times$} & 4.55 / 1.24$\times$ & 4.19 / 1.15$\times$ \\
+ Compaction, $K=4$ & 5.41 / 2.64$\times$ & 12.51 / 5.61$\times$ & 9.65 / 3.53$\times$ & 3.24 / 0.98$\times$ & 4.80 / 1.23$\times$ & \textbf{4.38} / 1.13$\times$ \\
\rowcolor{gray!15}
+ Full \method{}, $K=4$ & 5.83 / 3.10$\times$ & 12.25 / 5.31$\times$ & \textbf{9.97 / 3.75$\times$} & 3.24 / 1.03$\times$ & 4.80 / 1.28$\times$ & \textbf{4.38 / 1.18$\times$} \\
+ Compaction, $K=8$ & 5.80 / 2.90$\times$ & 13.35 / \textbf{6.11$\times$} & 7.86 / 2.60$\times$ & 3.24 / 0.98$\times$ & 4.81 / 1.23$\times$ & \textbf{4.38} / 1.12$\times$ \\
\rowcolor{gray!15}
+ Full \method{}, $K=8$ & 6.00 / \textbf{3.19$\times$} & 12.90 / 5.68$\times$ & 7.96 / 2.70$\times$ & 3.24 / 1.03$\times$ & 4.80 / 1.28$\times$ & \textbf{4.38 / 1.18$\times$} \\
+ Compaction, $K=16$ & 5.95 / 2.89$\times$ & 13.34 / 5.81$\times$ & 7.01 / 2.25$\times$ & 3.24 / 0.99$\times$ & \textbf{4.82} / 1.24$\times$ & 4.36 / 1.13$\times$ \\
\rowcolor{gray!15}
+ Full \method{}, $K=16$ & \textbf{6.05} / 3.08$\times$ & 13.04 / 5.56$\times$ & 6.83 / 2.27$\times$ & 3.24 / 1.03$\times$ & \textbf{4.82 / 1.29$\times$} & 4.37 / \textbf{1.18$\times$} \\
\bottomrule
\end{tabular}
\caption{\textbf{Complete 27-condition component breakdown, retention-horizon sweep, and repeat-distance stratification on Qwen3.5-9B VAGEN Sokoban.} Cells report trajectory-weighted accepted length followed by decode speedup across 50 held-out trajectories and 400 frozen requests, where all 9,600 newly measured speculative outputs and all 2,800 reused baseline outputs match autoregressive generation token for token, accompanying Figure~\ref{fig:qwen35-horizon}.}
\label{tab:app-qwen35}
\end{table*}

Tables~\ref{tab:app-lobo} and~\ref{tab:app-qwen35} provide the complete numerical matrices behind Figure~\ref{fig:rectifier-lobo}b and Figure~\ref{fig:qwen35-horizon}. In Table~\ref{tab:app-lobo}, zero-shot leave-one-benchmark-out rectifiers recover 83\% to 93\% of in-pool rectification speedup gains across BALROG, Sokoban, and Crafter while remaining completely neutral at 2.50$\times$ when transferring from three pixel games to 1080p Ubuntu desktop control on OSWorld-Verified, and single-turn evaluations on ScienceQA and AI2D confirm exact zero hidden-history attention mass and exact gate shutoff ($g = g_0 = 0$) across all 200 samples with zero acceptance or speedup degradation (2.84 / 1.66$\times$ on ScienceQA and 2.71 / 1.60$\times$ on AI2D, 200 of 200 lossless). Finally, Table~\ref{tab:app-qwen35} details all 27 speculative configurations across the three repeat-distance buckets on Qwen3.5-9B Sokoban: 138 requests repeat turn distance 1 and 87 repeat turn distance 2 for 225 short-range requests, 135 requests repeat explanations from 3 to 7 turns back, and 40 requests have no exact match. Isolating the 135 medium-range requests confirms that default $K = 2$ truncates copy sources inside DFlash's 4,096-token sliding window, dropping DFlash acceptance from 13.36 to 4.84, whereas expanding the horizon to $K = 8$ restores DFlash to 12.90 accepted tokens and 5.68$\times$ decode speedup with rectification, while full-attention MMFlash peaks sharply at $K = 4$ with 9.86 tokens and 3.85$\times$ before decaying as older turns re-enter its global attention span.

\subsection{Non-Greedy Sampling and Batched Speculative Decoding}
\label{app:temp-batch}

To verify that \method{} transfers beyond greedy single-request decoding without retraining, we evaluate both non-greedy stochastic sampling at temperatures $T \in \{0.0, 0.6, 1.0\}$ and GPU-batched speculative decoding at batch sizes $B \in \{1, 2, 4\}$ on Gemma~4 12B across both autoregressive chain EAGLE-3 and parallel block DFlash. We freeze 96 held-out requests drawn from 8 disjoint tasks across progress strata 1, 3, 5, and 7 on BALROG, VAGEN Sokoban, and Crafter, yielding 32 requests per benchmark with a pooled mean prompt length of 25{,}623 tokens and 1{,}800 paired GPU decode measurements. Both studies reuse the exact frozen drafter weights and greedy-calibrated rank-64 rectifiers from Section~\ref{sec:experiments} with zero recalibration, while default $K = 2$ compaction reduces mean draft context length by 90.8\% from 25{,}623 to 2{,}361 tokens.

For non-greedy sampling at $T > 0$, we apply exact lossless speculative rejection sampling~\citep{leviathan2023fast,chen2023accelerating}, accepting draft token $x_j$ with probability $\min(1, p_j(x_j) / q_j(x_j))$ and sampling the first rejected position from the normalized residual $\max(0, p_j - q_j)$ so the marginal output distribution matches autoregressive sampling at temperature $T$ identically. Table~\ref{tab:app-temp} shows that \method{} preserves consistent speedups across every benchmark and temperature without recalibration: pooled EAGLE-3 + \method{} achieves 4.51$\times$ at $T = 0.0$, 3.98$\times$ at $T = 0.6$, and 3.35$\times$ at $T = 1.0$, outperforming native EAGLE-3 by 1.99$\times$, 1.87$\times$, and 1.83$\times$, while DFlash + \method{} achieves 5.76$\times$, 5.13$\times$, and 4.27$\times$, outperforming native DFlash by 1.35$\times$, 1.33$\times$, and 1.45$\times$. At full stochastic temperature $T = 1.0$, \textcolor{myblue}{Visually Gated Feature Rectification} also increases pooled accepted length on both drafters, lifting EAGLE-3 from 3.82 to 4.00 tokens and DFlash from 3.33 to 3.94 tokens, confirming that realigning shifted target features improves the full draft probability distribution rather than only greedy argmax agreement.

For batched serving at $B \in \{1, 2, 4\}$, we length-bucket requests within each stratum, left-pad target sliding-window and full-attention caches into a unified batch tensor, mask rejected draft slots per sequence after each verification cycle, and apply per-sequence \textcolor{mygreen}{Turn-Aware Context Compaction} and \textcolor{myblue}{Visually Gated Feature Rectification} inside each batched drafter step. Pooled accepted length stays invariant across batch sizes, measuring 5.82, 5.80, and 5.80 tokens for EAGLE-3 + \method{} and 5.71, 5.70, and 5.70 tokens for DFlash + \method{} at $B = 1$, $2$, and $4$. Table~\ref{tab:app-batch} shows that \textbf{batching widens \method{}'s advantage over native drafting}. As $B$ scales from 1 to 4, uncompacted 25.6k-token draft caches saturate GPU memory bandwidth: native EAGLE-3 collapses from 2.26$\times$ to 1.27$\times$ with aggregate throughput stalling from 28.8 to 28.9 tok/s, and native DFlash plateaus from 59.6 to 62.6 tok/s while dropping from 4.27$\times$ to 2.75$\times$. By bounding each sequence's draft cache to 2.36k tokens, EAGLE-3 + \method{} scales cleanly to 92.2 pooled tok/s and 131.7 tok/s on BALROG at 4.05$\times$ over batched AR, widening its lead over native EAGLE-3 from 1.99$\times$ at $B = 1$ to 2.42$\times$ at $B = 2$ and 3.19$\times$ at $B = 4$, while DFlash + \method{} scales to 109.2 pooled tok/s and 156.1 tok/s on BALROG at 4.80$\times$ over batched AR, widening its lead over native DFlash from 1.35$\times$ to 1.49$\times$ and 1.74$\times$.

\begin{table*}[t]
\centering
\small
\setlength{\tabcolsep}{4.8pt}
\renewcommand{\arraystretch}{1.02}
\begin{tabular}{@{}lcccc@{}}
\toprule
\textbf{Temperature and Method} & \textbf{BALROG} & \textbf{VAGEN Sokoban} & \textbf{Crafter} & \textbf{Pooled, 96 req.} \\
\midrule
\multicolumn{5}{@{}l}{\textit{Temperature $T = 0.0$, Greedy Decoding, $B = 1$, 96 of 96 Exact Token Match Across All Methods}} \\
Autoregressive decoding, tok/s & 11.03 / 1.00$\times$ & 11.15 / 1.00$\times$ & 10.17 / 1.00$\times$ & 10.73 / 1.00$\times$ \\
EAGLE-3 & 5.62 / 2.39$\times$ & \textbf{6.14} / 2.28$\times$ & \textbf{5.91} / 2.17$\times$ & \textbf{5.92} / 2.26$\times$ \\
\rowcolor{gray!15}
EAGLE-3 + \method{} & \textbf{5.75} / \textbf{4.40$\times$} & 5.87 / \textbf{4.51$\times$} & 5.80 / \textbf{4.57$\times$} & 5.82 / \textbf{4.51$\times$} \\
DFlash & 5.47 / 4.46$\times$ & 5.66 / 4.46$\times$ & 5.09 / 4.01$\times$ & 5.39 / 4.27$\times$ \\
\rowcolor{gray!15}
DFlash + \method{} & \textbf{5.63} / \textbf{5.81$\times$} & \textbf{5.88} / \textbf{5.85$\times$} & \textbf{5.60} / \textbf{5.65$\times$} & \textbf{5.71} / \textbf{5.76$\times$} \\
\addlinespace[2pt]
\cmidrule(lr){1-5}
\addlinespace[1.5pt]
\multicolumn{5}{@{}l}{\textit{Temperature $T = 0.6$, Exact Lossless Stochastic Speculative Sampling, $B = 1$}} \\
Autoregressive decoding, tok/s & 11.02 / 1.00$\times$ & 10.98 / 1.00$\times$ & 10.30 / 1.00$\times$ & 10.76 / 1.00$\times$ \\
EAGLE-3 & 5.14 / 2.16$\times$ & \textbf{5.30} / 2.16$\times$ & 5.40 / 2.11$\times$ & \textbf{5.30} / 2.13$\times$ \\
\rowcolor{gray!15}
EAGLE-3 + \method{} & \textbf{5.36} / \textbf{4.16$\times$} & 4.81 / \textbf{3.80$\times$} & \textbf{5.43} / \textbf{4.10$\times$} & 5.17 / \textbf{3.98$\times$} \\
DFlash & 4.86 / 4.04$\times$ & 4.49 / 3.82$\times$ & 4.94 / 3.80$\times$ & 4.74 / 3.85$\times$ \\
\rowcolor{gray!15}
DFlash + \method{} & \textbf{5.40} / \textbf{5.33$\times$} & \textbf{4.77} / \textbf{5.00$\times$} & \textbf{5.27} / \textbf{5.18$\times$} & \textbf{5.10} / \textbf{5.13$\times$} \\
\addlinespace[2pt]
\cmidrule(lr){1-5}
\addlinespace[1.5pt]
\multicolumn{5}{@{}l}{\textit{Temperature $T = 1.0$, Exact Lossless Stochastic Speculative Sampling, $B = 1$}} \\
Autoregressive decoding, tok/s & 10.73 / 1.00$\times$ & 10.93 / 1.00$\times$ & 9.94 / 1.00$\times$ & 10.51 / 1.00$\times$ \\
EAGLE-3 & \textbf{3.88} / 2.00$\times$ & 3.38 / 1.73$\times$ & 4.33 / 1.86$\times$ & 3.82 / 1.84$\times$ \\
\rowcolor{gray!15}
EAGLE-3 + \method{} & 3.57 / \textbf{3.08$\times$} & \textbf{3.87} / \textbf{3.26$\times$} & \textbf{4.51} / \textbf{3.68$\times$} & \textbf{4.00} / \textbf{3.35$\times$} \\
DFlash & 3.40 / 3.00$\times$ & 3.01 / 2.72$\times$ & 3.71 / 3.19$\times$ & 3.33 / 2.95$\times$ \\
\rowcolor{gray!15}
DFlash + \method{} & \textbf{4.09} / \textbf{4.33$\times$} & \textbf{3.71} / \textbf{4.05$\times$} & \textbf{4.12} / \textbf{4.46$\times$} & \textbf{3.94} / \textbf{4.27$\times$} \\
\bottomrule
\end{tabular}
\caption{\textbf{Non-greedy stochastic speculative sampling on Gemma~4 12B across temperatures $T \in \{0.0, 0.6, 1.0\}$.} Across 96 held-out requests spanning BALROG, VAGEN Sokoban, and Crafter with mean prompt length 25{,}623 tokens, speculative cells report accepted length followed by throughput-normalized decode speedup over autoregressive sampling at the same temperature; autoregressive rows report baseline throughput in tokens per second and 1.00$\times$ parity. Non-greedy runs use exact rejection sampling~\citep{leviathan2023fast,chen2023accelerating} and reuse the greedy-calibrated \method{} rectifiers without retraining.}
\label{tab:app-temp}
\end{table*}

\begin{table*}[t]
\centering
\small
\setlength{\tabcolsep}{4.8pt}
\renewcommand{\arraystretch}{1.02}
\begin{tabular}{@{}lcccc@{}}
\toprule
\textbf{Batch Size and Method} & \textbf{BALROG} & \textbf{VAGEN Sokoban} & \textbf{Crafter} & \textbf{Pooled, 96 req.} \\
\midrule
\multicolumn{5}{@{}l}{\textit{Batch Size $B = 1$, $T = 0.0$}} \\
Batched AR, agg. tok/s & 11.03 / 1.00$\times$ & 11.15 / 1.00$\times$ & 10.17 / 1.00$\times$ & 10.73 / 1.00$\times$ \\
EAGLE-3 & 26.4 / 2.39$\times$ & 25.5 / 2.28$\times$ & 22.0 / 2.17$\times$ & 24.3 / 2.26$\times$ \\
\rowcolor{gray!15}
EAGLE-3 + \method{} & \textbf{48.6} / \textbf{4.40$\times$} & \textbf{50.2} / \textbf{4.51$\times$} & \textbf{46.5} / \textbf{4.57$\times$} & \textbf{48.4} / \textbf{4.51$\times$} \\
DFlash & 49.2 / 4.46$\times$ & 49.7 / 4.46$\times$ & 40.8 / 4.01$\times$ & 45.8 / 4.27$\times$ \\
\rowcolor{gray!15}
DFlash + \method{} & \textbf{64.0} / \textbf{5.81$\times$} & \textbf{65.2} / \textbf{5.85$\times$} & \textbf{57.5} / \textbf{5.65$\times$} & \textbf{61.8} / \textbf{5.76$\times$} \\
\addlinespace[2pt]
\cmidrule(lr){1-5}
\addlinespace[1.5pt]
\multicolumn{5}{@{}l}{\textit{Batch Size $B = 2$, $T = 0.0$}} \\
Batched AR, agg. tok/s & 19.08 / 1.00$\times$ & 18.51 / 1.00$\times$ & 14.01 / 1.00$\times$ & 16.63 / 1.00$\times$ \\
EAGLE-3 & 34.4 / 1.80$\times$ & 32.1 / 1.73$\times$ & 23.7 / 1.69$\times$ & 28.8 / 1.73$\times$ \\
\rowcolor{gray!15}
EAGLE-3 + \method{} & \textbf{78.2} / \textbf{4.10$\times$} & \textbf{75.9} / \textbf{4.10$\times$} & \textbf{60.2} / \textbf{4.30$\times$} & \textbf{69.6} / \textbf{4.18$\times$} \\
DFlash & 75.1 / 3.93$\times$ & 70.9 / 3.83$\times$ & 46.0 / 3.28$\times$ & 59.6 / 3.58$\times$ \\
\rowcolor{gray!15}
DFlash + \method{} & \textbf{103.1} / \textbf{5.40$\times$} & \textbf{102.6} / \textbf{5.54$\times$} & \textbf{71.9} / \textbf{5.14$\times$} & \textbf{88.5} / \textbf{5.32$\times$} \\
\addlinespace[2pt]
\cmidrule(lr){1-5}
\addlinespace[1.5pt]
\multicolumn{5}{@{}l}{\textit{Batch Size $B = 4$, $T = 0.0$}} \\
Batched AR, agg. tok/s & 30.65 / 1.00$\times$ & 29.31 / 1.00$\times$ & 16.30 / 1.00$\times$ & 22.75 / 1.00$\times$ \\
EAGLE-3 & 38.0 / 1.24$\times$ & 35.0 / 1.19$\times$ & 21.7 / 1.33$\times$ & 28.9 / 1.27$\times$ \\
\rowcolor{gray!15}
EAGLE-3 + \method{} & \textbf{131.7} / \textbf{4.30$\times$} & \textbf{115.8} / \textbf{3.95$\times$} & \textbf{65.7} / \textbf{4.03$\times$} & \textbf{92.2} / \textbf{4.05$\times$} \\
DFlash & 112.2 / 3.66$\times$ & 89.2 / 3.04$\times$ & 39.3 / 2.41$\times$ & 62.6 / 2.75$\times$ \\
\rowcolor{gray!15}
DFlash + \method{} & \textbf{156.1} / \textbf{5.09$\times$} & \textbf{148.3} / \textbf{5.06$\times$} & \textbf{74.6} / \textbf{4.58$\times$} & \textbf{109.2} / \textbf{4.80$\times$} \\
\bottomrule
\end{tabular}
\caption{\textbf{GPU-batched speculative decoding on Gemma~4 12B across batch sizes $B \in \{1, 2, 4\}$.} Requests are length-bucketed within each stratum across the same 96 held-out prompts using a left-padded target cache with per-sequence masked verification and per-sequence \method{} compaction and rectification. Cells report aggregate decode throughput in tokens per second followed by speedup relative to batched autoregressive decoding at the same $B$; mean draft context length drops by 90.8\% from 25{,}623 to 2{,}361 tokens.}
\label{tab:app-batch}
\end{table*}

\subsection{Equal-Budget Comparison Against Lossless Drafter-Side KV Compression}
\label{app:kv-baselines}

\begin{table*}[t]
\centering
\footnotesize
\setlength{\tabcolsep}{3.4pt}
\renewcommand{\arraystretch}{1.02}
\begin{tabular}{@{}lccccccc@{}}
\toprule
\textbf{Drafter Policy} & \textbf{Draft KV} & \textbf{BALROG} & \textbf{Sokoban} & \textbf{Crafter} & \textbf{OSWorld} & \textbf{4-Bench Avg.} & \textbf{Pooled} \\
\midrule
\multicolumn{8}{@{}l}{\textit{AR Decode, tok/s: BALROG 11.58, Sokoban 5.82, Crafter 7.29, OSWorld 7.95, Pooled 7.49; Exact Match: 96/96 All Methods}} \\
Native HiViS & 12{,}721 & 4.29 / 1.82$\times$ & 2.50 / 1.23$\times$ & 2.90 / 1.20$\times$ & 2.76 / 1.47$\times$ & 3.11 / 1.43$\times$ & 2.84 / 1.37$\times$ \\
DLite-style, $K = 0$ & 598 & 2.58 / 1.52$\times$ & 2.02 / 1.31$\times$ & 1.97 / 1.24$\times$ & 2.39 / 1.45$\times$ & 2.24 / 1.38$\times$ & 2.26 / 1.38$\times$ \\
\addlinespace[1.5pt]
\cmidrule(lr){1-8}
\addlinespace[1.5pt]
\multicolumn{8}{@{}l}{\textit{Equal Per-Request Draft KV Budget $L_K = |C_K|$, 89.7\% Cut vs.\ Native HiViS, with Contiguous Rotary Positions}} \\
StreamingLLM-style & 1{,}312 & 4.83 / 2.46$\times$ & 3.70 / 1.93$\times$ & 4.83 / 2.40$\times$ & 4.85 / 2.49$\times$ & 4.55 / 2.32$\times$ & 4.51 / 2.27$\times$ \\
H2O-style & 1{,}312 & 4.92 / 2.49$\times$ & 3.93 / 2.01$\times$ & 4.87 / 2.42$\times$ & 4.79 / 2.47$\times$ & 4.63 / 2.35$\times$ & 4.57 / 2.30$\times$ \\
SnapKV-style & 1{,}312 & 4.89 / 2.49$\times$ & 2.50 / 1.46$\times$ & 4.90 / 2.43$\times$ & 3.74 / 2.01$\times$ & 4.01 / 2.10$\times$ & 3.55 / 1.86$\times$ \\
\textcolor{mygreen}{Compaction}, $K = 2$ & 1{,}312 & 4.98 / 2.51$\times$ & 3.82 / 1.98$\times$ & 4.77 / 2.37$\times$ & 4.78 / 2.45$\times$ & 4.59 / 2.33$\times$ & 4.53 / 2.27$\times$ \\
\rowcolor{gray!15}
Full \method{} & 1{,}312 & \textbf{5.50 / 2.71$\times$} & \textbf{5.16 / 2.50$\times$} & \textbf{5.60 / 2.69$\times$} & \textbf{5.04 / 2.56$\times$} & \textbf{5.33 / 2.61$\times$} & \textbf{5.18 / 2.56$\times$} \\
\bottomrule
\end{tabular}
\caption{\textbf{Full per-benchmark comparison against equal-budget lossless drafter-side KV compression baselines on Qwen2.5-VL-7B + HiViS.} Over 96 stratified held-out requests across 24 trajectories from all four benchmarks, cells report accepted length followed by paired decode speedup over greedy autoregressive decoding; all 768 speculative and autoregressive runs achieve exact token-for-token and stop-reason parity. Mean draft KV per benchmark drops from 7{,}772 to 802 on BALROG, 17{,}400 to 1{,}631 on Sokoban, 17{,}451 to 1{,}856 on Crafter, and 8{,}260 to 960 on OSWorld-Verified.}
\label{tab:app-kv-baselines}
\end{table*}

To isolate how \method{} differs from general KV-cache eviction and history-free drafting under lossless verification, we adapt four canonical compression policies directly to the Qwen2.5-VL-7B HiViS drafter interface across all four agent benchmarks. Using 96 stratified held-out requests from the Table~\ref{tab:ablation} cohort across 24 trajectories and turns 9 to 60 with mean prompt length 17{,}759 tokens, all methods run in rotated order from an identical full-history target prefill and match greedy autoregressive outputs on all 768 runs. At the exact per-request draft KV budget $L_K = |C_K|$ of \method{} at $K = 2$, cutting mean draft context by 89.7\% from 12{,}721 to 1{,}312 text tokens, every baseline receives contiguous rotary positions $0 \ldots L_K - 1$: DLite-style~\citep{dlite2026} keeps only the system prompt and current turn at $K = 0$, StreamingLLM-style~\citep{xiao2024efficient} keeps 4 attention sinks plus $L_K - 4$ recent tokens, H2O-style~\citep{zhang2023h2o} pairs 50\% recent tokens with 50\% cumulative-attention heavy hitters across target layers, and SnapKV-style~\citep{li2024snapkv} pairs the 32-token observation window with average-pooled top-$k$ attention tokens, without charging H2O or SnapKV for target attention-scoring latency.

Table~\ref{tab:app-kv-baselines} reports the full per-benchmark results accompanying Table~\ref{tab:kv-compression}. Dropping prior turns in DLite degrades accepted length below native HiViS on every benchmark to 2.24 tokens and 1.38$\times$ macro speedup despite a 95.3\% shorter draft cache. SnapKV matches recency-preserving baselines on BALROG at 2.49$\times$ and Crafter at 2.43$\times$, yet drops to 2.50 tokens and 1.46$\times$ on Sokoban and 3.74 tokens and 2.01$\times$ on OSWorld-Verified because pooling over the final 32 prompt tokens scatters budget onto global template headers instead of contiguous recent turns. StreamingLLM at 4.55 tokens and 2.32$\times$ and H2O at 4.63 tokens and 2.35$\times$ are strong drafter-side baselines that \textcolor{mygreen}{Turn-Aware Context Compaction} matches at 4.59 tokens and 2.33$\times$ using $O(1)$ turn boundaries. Because KV eviction cannot rectify target visual feature shift, adding \textcolor{myblue}{Visually Gated Feature Rectification} in full \method{} leads every baseline on every benchmark, adding 0.58 tokens on BALROG, 1.23 on Sokoban, 0.70 on Crafter, and 0.19 on OSWorld-Verified to reach 5.33 tokens and 2.61$\times$ macro speedup and 5.18 tokens and 2.56$\times$ pooled speedup.

\subsection{Before-and-After Rectification Representation and Gate Probe}
\label{app:rectifier-probe}

\begin{figure*}[t]
  \centering
  \includegraphics[width=\textwidth]{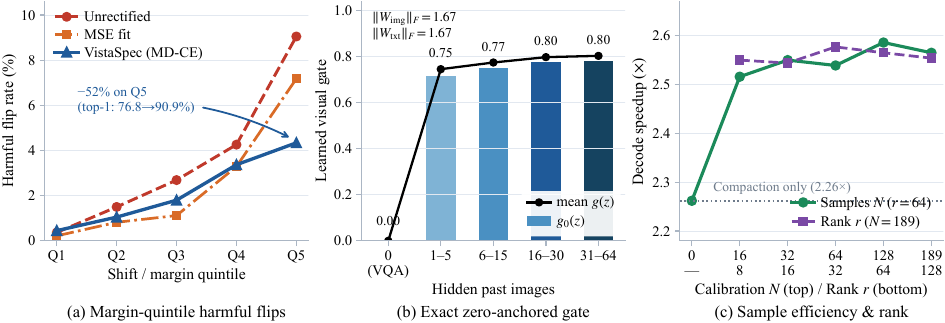}
  \caption{\textbf{Rectifier mechanism closure, visual gate activation, and architecture scaling on Qwen2.5-VL-7B + HiViS.} (a) Harmful flip rate across raw shift-over-margin quintiles Q1--Q5 on 6{,}684 held-out validation tokens before and after rectification. (b) Learned zero-anchored visual gates $g(z)$ and $g_0(z)$ from exact zero shutoff on single-turn VQA through 64-turn episodes, alongside visual versus text gate Frobenius norms. (c) Real GPU decode speedup over 96 stratified held-out requests as calibration sample size $N$ and adapter rank $r$ vary.}
  \label{fig:app-rectifier-probe}
  \vspace{-6pt}
\end{figure*}

\begin{table*}[t]
\centering
\footnotesize
\setlength{\tabcolsep}{3.0pt}
\renewcommand{\arraystretch}{1.02}
\begin{tabular}{@{}lccccccc@{}}
\toprule
\textbf{Variant (Qwen2.5-VL-7B + HiViS)} & \textbf{Rel.\ L2} & \textbf{Cos.\ $\delta$} & \textbf{All Flip} & \textbf{Q5 Flip} & \textbf{Q5 Top-1} & \textbf{Depth-6} & \textbf{Chain} \\
\midrule
Clean recent-2 target ref. & 0.000 & --- & --- & --- & 73.00\% & 83.68\% & 3.928 \\
Unrectified \textcolor{mygreen}{Compaction} ($r = 0$) & 0.306 & 0.000 & 3.58\% & 9.05\% & 76.81\% & 81.46\% & 3.764 \\
\addlinespace[1.5pt]
+ Rectifier, MSE fit & \textbf{0.273} & \textbf{0.450} & 2.53\% & 7.18\% & 78.53\% & 81.46\% & 3.928 \\
+ Rectifier, single-depth CE & 0.342 & 0.004 & \textbf{1.15\%} & \textbf{2.47\%} & \textbf{93.64\%} & 80.99\% & 4.020 \\
\rowcolor{gray!15}
+ \textcolor{myblue}{Rectifier}, \method{} multi-depth CE & 0.459 & 0.015 & 2.20\% & 4.34\% & 90.88\% & \textbf{94.98\%} & \textbf{5.160} \\
\bottomrule
\end{tabular}
\caption{\textbf{Representation-level before-and-after rectification probe over 63 held-out validation requests (6{,}684 scored reply tokens across all four benchmarks).} Tokens are stratified into quintiles Q1--Q5 by raw shift-over-margin $\lVert \delta \rVert_2 / \gamma$ relative to clean recent-2-only target features; MSE regression shrinks Euclidean residual distance yet leaves high-risk Q5 flips elevated, single-depth CE overfits depth 1 and drops depth-6 survival below unrectified compaction, whereas \method{} multi-depth CE cuts Q5 harmful flips by 52\%, lifts Q5 top-1 by 14.1 points, and raises depth-6 survival to 94.98\%.}
\label{tab:app-rectifier-probe}
\end{table*}

To close the mechanistic loop between Section~\ref{sec:find-shift} (Proposition~\ref{prop:margin}) and Section~\ref{sec:rectification}, we directly probe all 63 held-out validation requests (6{,}684 scored reply tokens spanning BALROG, Sokoban, Crafter, and OSWorld-Verified) by pairing full-history target features $h_t$ with clean recent-2-only target features $\bar{h}_t$ computed on identical reply tokens. Table~\ref{tab:app-rectifier-probe} and Figure~\ref{fig:app-rectifier-probe}a reveal why multi-depth cross-entropy dramatically outperforms Euclidean MSE fitting. Regressing onto $\delta = h_t - \bar{h}_t$ via MSE indeed shrinks raw relative L2 distance from 0.306 to 0.273 with 0.450 cosine alignment, yet most Euclidean shift lies orthogonal to the drafter's decision boundary, so narrow-margin Q5 harmful flips stay high at 7.18\% (versus 9.05\% unrectified) and greedy chain length improves modestly from 3.764 to 3.928. Conversely, single-depth CE aggressively separates depth-1 boundaries (raising Q5 top-1 to 93.64\%) but degrades deeper autoregressive steps when the drafter consumes its own unrectified states, dropping depth-6 conditional acceptance to 80.99\% (chain length 4.020). \method{} multi-depth CE instead aligns features along multi-step logit decision margins: it cuts Q5 harmful flips by 52\% from 9.05\% to 4.34\%, lifts Q5 top-1 by 14.1 percentage points from 76.81\% to 90.88\%, and lifts depth-6 survival from 81.46\% to 94.98\% for a greedy chain length of 5.160.

Figure~\ref{fig:app-rectifier-probe}b further confirms that the learned visual gate matches the theoretical saturation behavior derived in Appendix~\ref{app:proofs}. Evaluating the exact \method{} checkpoint across all 252 calibration items plus 200 zero-history single-turn VQA items shows both the rank-64 gate $g(z)$ and offset gate $g_0(z)$ shutting off at exact $0.000$ at zero hidden images via the scalar envelope $\alpha(0) = \alpha_0(0) = 0$, then rising monotonically and concavely with hidden visual history: mean $g(z)$ climbs from 0.746 at 1--5 past images to 0.775 at 6--15, 0.798 at 16--30, and 0.804 at 31--64 (while $g_0(z)$ climbs smoothly from 0.718 to 0.750, 0.777, and 0.783). Both image and text attention channels carry balanced positive weights ($\lVert W_{\text{img}} \rVert_F = 1.668$, $\lVert W_{\text{text}} \rVert_F = 1.671$), allowing the gate to shut off strictly at zero history while saturating smoothly across multi-turn episodes.

\subsection{Rectifier Gating, Rank, and Sample-Efficiency Ablations}
\label{app:rectifier-arch}

\begin{table*}[t]
\centering
\scriptsize
\setlength{\tabcolsep}{3.4pt}
\renewcommand{\arraystretch}{1.02}
\begin{tabular}{@{}lccccccc@{}}
\toprule
\textbf{Rectifier Variant (Qwen2.5-VL-7B + HiViS)} & \textbf{Params} & \textbf{Val} & \textbf{Acc.} & \textbf{Spd.} & \textbf{VQA Acc./Spd.} & \textbf{VQA $g$/$g_0$} & \textbf{Exact} \\
\midrule
\textcolor{mygreen}{Compaction} only ($N = 0$) & 0 & 3.764 & 4.53 & 2.26$\times$ & 2.77 / 1.63$\times$ & 0.000 / 0.000 & 296/296 \\
\addlinespace[1.5pt]
\multicolumn{8}{@{}l}{\textit{Subspace \& Gating Ablation on HiViS ($r = 64$, $N = 189$ calibration requests)}} \\
Constant offset ($r = 0$, $c$ only) & 0.004M & 4.154 & 4.88 & 2.42$\times$ & 2.77 / 1.63$\times$ & 0.000 / 1.000 & 296/296 \\
Ungated static ($W{=}0, w_0{=}0$) & 0.46M & 5.149 & \textbf{5.19} & 2.56$\times$ & 2.74 / 1.61$\times$ & 0.518 / 0.508 & 296/296 \\
Text-mass gated ($u_{\text{text}}$) & 0.47M & \textbf{5.163} & \textbf{5.19} & 2.56$\times$ & \textbf{2.77 / 1.63$\times$} & \textbf{0.000 / 0.000} & 296/296 \\
Image-mass gated ($u_{\text{img}}$) & 0.47M & 5.151 & 5.17 & 2.56$\times$ & \textbf{2.77 / 1.63$\times$} & \textbf{0.000 / 0.000} & 296/296 \\
\rowcolor{gray!15}
Full visual + text (\method{}) & 0.47M & 5.161 & 5.18 & \textbf{2.57$\times$} & \textbf{2.77 / 1.63$\times$} & \textbf{0.000 / 0.000} & 296/296 \\
\addlinespace[1.5pt]
\multicolumn{8}{@{}l}{\textit{Adapter Rank Sensitivity on HiViS (full zero-anchored gate, $N = 189$)}} \\
Rank $r = 8$ & 0.06M & 5.100 & 5.15 & 2.55$\times$ & 2.77 / 1.63$\times$ & 0.000 / 0.000 & 296/296 \\
Rank $r = 16$ & 0.12M & 5.143 & 5.16 & 2.54$\times$ & 2.77 / 1.63$\times$ & 0.000 / 0.000 & 296/296 \\
Rank $r = 32$ & 0.23M & 5.162 & \textbf{5.21} & \textbf{2.58$\times$} & 2.77 / 1.63$\times$ & 0.000 / 0.000 & 296/296 \\
Rank $r = 64$ (\method{} default) & 0.47M & 5.161 & 5.18 & 2.57$\times$ & 2.77 / 1.63$\times$ & 0.000 / 0.000 & 296/296 \\
Rank $r = 128$ & 0.93M & \textbf{5.172} & 5.16 & 2.55$\times$ & 2.77 / 1.63$\times$ & 0.000 / 0.000 & 296/296 \\
\addlinespace[1.5pt]
\multicolumn{8}{@{}l}{\textit{Calibration Sample Efficiency on HiViS (full zero-anchored gate, $r = 64$)}} \\
$N = 16$ (4/bench) & 0.47M & 4.776 & 5.12 & 2.52$\times$ & 2.77 / 1.63$\times$ & 0.000 / 0.000 & 296/296 \\
$N = 32$ (8/bench) & 0.47M & 4.935 & 5.17 & 2.55$\times$ & 2.77 / 1.63$\times$ & 0.000 / 0.000 & 296/296 \\
$N = 64$ (16/bench) & 0.47M & 5.011 & 5.15 & 2.54$\times$ & 2.77 / 1.63$\times$ & 0.000 / 0.000 & 296/296 \\
$N = 128$ (32/bench) & 0.47M & 5.154 & \textbf{5.23} & \textbf{2.59$\times$} & 2.77 / 1.63$\times$ & 0.000 / 0.000 & 296/296 \\
$N = 189$ (full split) & 0.47M & \textbf{5.161} & 5.18 & 2.57$\times$ & 2.77 / 1.63$\times$ & 0.000 / 0.000 & 296/296 \\
\midrule
\textbf{Cross-Arch.\ Gating (Gemma~4 + EAGLE-3)} & \textbf{Params} & \textbf{Val} & \textbf{Acc.} & \textbf{Spd.} & \textbf{Stratum-1} & \textbf{OSWorld} & \textbf{$\Delta$ Comp.} \\
\midrule
\textcolor{mygreen}{Compaction} only ($N = 0$) & 0 & 4.046 & 4.88 & 3.24$\times$ & 4.30 / 2.65$\times$ & 4.31 / 2.82$\times$ & --- \\
Constant offset ($r = 0$, $c$ only) & 0.004M & 4.274 & 5.06 & 3.35$\times$ & 4.23 / 2.63$\times$ & 4.38 / 2.87$\times$ & +0.18 / +0.12$\times$ \\
Ungated static ($W{=}0, w_0{=}0$) & 0.50M & 4.656 & 5.08 & 3.36$\times$ & 4.27 / 2.64$\times$ & 4.28 / 2.80$\times$ & +0.20 / +0.12$\times$ \\
\rowcolor{gray!15}
Full visual + text (\method{}) & 0.50M & \textbf{4.677} & \textbf{5.28} & \textbf{3.46$\times$} & \textbf{4.74 / 2.91$\times$} & \textbf{4.50 / 2.93$\times$} & \textbf{+0.40 / +0.23$\times$} \\
\bottomrule
\end{tabular}
\caption{\textbf{Architecture, gating, rank, and sample-efficiency ablations on Qwen2.5-VL-7B + HiViS and cross-architecture gating validation on Gemma~4 12B + EAGLE-3.} Upper block evaluates all 14 HiViS variants across 96 stratified multi-turn agent requests plus all 200 zero-history single-turn VQA requests (100 ScienceQA + 100 AI2D, where native HiViS achieves 2.74 / 1.61$\times$; 4{,}144/4{,}144 lossless runs). Lower block evaluates the identical gating comparison on Gemma~4 12B + EAGLE-3 over 96 stratified requests spanning all four benchmarks and strata $\{1, 3, 5, 7\}$, reporting pooled accepted length / decode speedup alongside early-turn Stratum-1 and cross-domain OSWorld-Verified slices.}
\label{tab:app-rectifier-arch}
\end{table*}

Table~\ref{tab:app-rectifier-arch} and Figure~\ref{fig:app-rectifier-probe}c ablate every internal component of Equation~\eqref{eq:rectifier} across both Qwen2.5-VL-7B + HiViS (4{,}144 lossless GPU runs) and Gemma~4 12B + EAGLE-3 (480 GPU runs). Four clear conclusions emerge. First, \textbf{the rank-64 subspace is essential}: removing the low-rank projection in the constant-offset baseline ($r = 0$, $c$ only) captures only 54\% of HiViS's rectification gain (4.88 / 2.42$\times$ versus 5.18 / 2.57$\times$ over 4.53 / 2.26$\times$ compaction alone, and validation chain length 4.154 versus 5.161) and only 45\% on Gemma~4 EAGLE-3 (5.06 versus 5.28). Second, \textbf{zero-anchored visual gating eliminates zero-history regression on VQA}: removing $z$ conditioning in the ungated HiViS adapter leaves both gates permanently open ($g = 0.518$, $g_0 = 0.508$), degrading 200-request VQA to 2.74 / 1.61$\times$, whereas every zero-anchored variant shuts off identically ($g = g_0 = 0.000$) to match compaction-only VQA at 2.77 / 1.63$\times$ with zero degradation. Third, \textbf{visual gating yields a decisive multi-turn gain under strong cross-turn heterogeneity}: on Gemma~4 12B + EAGLE-3 across 96 stratified requests, static ungated adaptation over-corrects early-turn prompts (dropping Stratum-1 from 4.30 to 4.27 tokens) and regresses on OSWorld-Verified (4.31 down to 4.28), limiting net pooled gain to +0.20 tokens (+0.12$\times$ speedup). Conditioning on hidden-history attention in \method{} \textbf{doubles} the net accepted-length gain to +0.40 tokens (5.28 / 3.46$\times$, nearly doubling the speedup gain to +0.23$\times$), lifting Stratum-1 by +0.47 tokens over ungated (4.74 / 2.91$\times$) and flipping OSWorld-Verified from a $-$0.03 static regression into a +0.19 gain (4.50 / 2.93$\times$). Fourth, across HiViS ranks $r \in \{8, 16, 32, 64, 128\}$ and calibration budgets $N \in \{16, 32, 64, 128, 189\}$, even $r = 8$ (0.06M parameters, 0.0008\% of the target model) recovers 94\% of speedup gains at 2.55$\times$, and just 16 requests (4 per benchmark) recover 84\% of speedup gains (5.12 / 2.52$\times$), saturating cleanly by $N = 128$ (5.23 / 2.59$\times$).

\subsection{Cross-Model Compaction vs.\ Rectification Breakdown and OSWorld Horizon Sweep}
\label{app:cross-compaction}

\begin{figure*}[t]
  \centering
  \includegraphics[width=\textwidth]{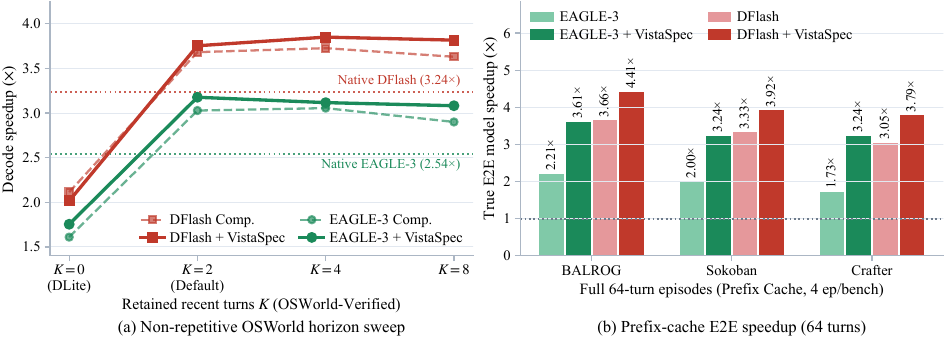}
  \caption{\textbf{Non-repetitive OSWorld horizon trade-off and true 64-turn prefix-cache end-to-end speedups on Gemma~4 12B.} (a) Decode speedup across retention horizons $K \in \{0, 2, 4, 8\}$ on 24 stratified OSWorld-Verified requests: history-free $K = 0$ collapses while $K = 2$ maximizes EAGLE-3 speedup and $K \in \{2, 4\}$ saturates DFlash well above native drafting. (b) True end-to-end model speedup (incremental prefill plus decode) averaged across four complete 64-turn episodes per benchmark (768 turns total) with verified target prefix-cache reuse on BALROG, VAGEN Sokoban, and Crafter.}
  \label{fig:app-osworld-prefix}
  \vspace{-6pt}
\end{figure*}

\begin{table*}[t]
\centering
\footnotesize
\setlength{\tabcolsep}{3.4pt}
\renewcommand{\arraystretch}{0.96}
\begin{tabular}{@{}llcccc@{}}
\toprule
\textbf{Drafter} & \textbf{Setting ($K = 2$)} & \textbf{BALROG} & \textbf{Sokoban} & \textbf{Crafter} & \textbf{OSWorld} \\
\midrule
\multicolumn{6}{@{}l}{\textit{Gemma~4 12B (96 requests, 24/bench; draft KV cut 90.5\% from 24{,}225 to 2{,}300)}} \\
EAGLE-3 & Native (Full KV) & 5.49 / 2.37$\times$ & 6.16 / 2.29$\times$ & 5.77 / 2.21$\times$ & 3.85 / 2.54$\times$ \\
EAGLE-3 & + \textcolor{mygreen}{Compaction} only & 4.53 / 3.73$\times$ & 5.23 / 4.18$\times$ & 5.05 / 4.10$\times$ & 3.55 / 3.03$\times$ \\
\rowcolor{gray!15}
EAGLE-3 & + Full \method{} & \textbf{6.00 / 4.55$\times$} & \textbf{5.89 / 4.56$\times$} & \textbf{5.76 / 4.50$\times$} & \textbf{3.80 / 3.18$\times$} \\
\addlinespace[1.5pt]
DFlash & Native (Full KV) & 5.52 / 4.47$\times$ & 5.63 / 4.41$\times$ & 4.98 / 3.87$\times$ & 3.49 / 3.24$\times$ \\
DFlash & + \textcolor{mygreen}{Compaction} only & 4.89 / 4.90$\times$ & 5.21 / 5.26$\times$ & 4.78 / 4.90$\times$ & 3.29 / 3.68$\times$ \\
\rowcolor{gray!15}
DFlash & + Full \method{} & \textbf{5.98 / 5.94$\times$} & \textbf{5.89 / 5.86$\times$} & \textbf{5.42 / 5.43$\times$} & \textbf{3.31 / 3.75$\times$} \\
\midrule
\multicolumn{6}{@{}l}{\textit{Qwen3.5-9B (72 req.\ BALROG/Crafter/OSWorld, 72/72 lossless; Sokoban 400 req.\ in Table~\ref{tab:app-qwen35})}} \\
EAGLE-3 & Native (Full KV) & 6.03 / 2.19$\times$ & 5.50 / 2.18$\times$ & 5.78 / 1.87$\times$ & 5.22 / 1.98$\times$ \\
EAGLE-3 & + \textcolor{mygreen}{Compaction} only & 5.48 / 2.28$\times$ & 4.20 / 1.83$\times$ & 5.95 / 2.96$\times$ & 4.91 / 2.11$\times$ \\
\rowcolor{gray!15}
EAGLE-3 & + Full \method{} & \textbf{5.96 / 2.86$\times$} & \textbf{4.59 / 2.14$\times$} & \textbf{6.05 / 3.19$\times$} & \textbf{5.17 / 2.49$\times$} \\
\addlinespace[1.5pt]
DFlash & Native (Full KV) & 13.71 / 4.65$\times$ & 11.51 / 4.34$\times$ & 12.62 / 4.12$\times$ & 10.97 / 4.00$\times$ \\
DFlash & + \textcolor{mygreen}{Compaction} only & 12.64 / 4.65$\times$ & 7.46 / 2.75$\times$ & 12.24 / 5.03$\times$ & 9.74 / 3.69$\times$ \\
\rowcolor{gray!15}
DFlash & + Full \method{} & \textbf{13.31 / 5.96$\times$} & \textbf{7.55 / 2.89$\times$} & \textbf{13.01 / 6.10$\times$} & \textbf{9.83 / 4.03$\times$} \\
\addlinespace[1.5pt]
MMFlash & Native (Full KV) & 7.92 / 2.03$\times$ & 5.77 / 1.70$\times$ & 6.32 / 1.73$\times$ & 6.21 / 1.79$\times$ \\
MMFlash & + \textcolor{mygreen}{Compaction} only & 10.57 / 3.48$\times$ & 6.48 / 2.37$\times$ & 10.59 / 4.03$\times$ & 8.95 / 3.14$\times$ \\
\rowcolor{gray!15}
MMFlash & + Full \method{} & \textbf{12.64 / 5.05$\times$} & \textbf{6.66 / 2.56$\times$} & \textbf{12.24 / 5.22$\times$} & \textbf{9.65 / 3.91$\times$} \\
\midrule
\multicolumn{6}{@{}l}{\textit{Qwen2.5-VL-7B + MSD (64 req., 16/bench, 64/64 lossless; HiViS in Table~\ref{tab:ablation})}} \\
MSD & + \textcolor{mygreen}{Compaction} only & 4.17 / 2.17$\times$ & 2.86 / 1.55$\times$ & 3.72 / 1.95$\times$ & 3.99 / 2.13$\times$ \\
\rowcolor{gray!15}
MSD & + Full \method{} & \textbf{5.55 / 2.73$\times$} & \textbf{4.64 / 2.25$\times$} & \textbf{5.65 / 2.64$\times$} & \textbf{5.04 / 2.58$\times$} \\
\bottomrule
\end{tabular}
\caption{\textbf{Cross-model separation of Turn-Aware Context Compaction versus Visually Gated Feature Rectification across all three target architectures.} Cells report verified accepted draft tokens per cycle / paired decode speedup over greedy AR; bold marks the higher metric between compaction alone and full \method{}. Adding Visually Gated Feature Rectification strictly improves both accepted length and decode speedup over compaction alone on all 24 of 24 evaluated pairs: all 8 Gemma~4 pairs, all 12 Qwen3.5-9B pairs, and all 4 Qwen2.5-VL MSD pairs.}
\label{tab:app-cross-compaction}
\end{table*}

Table~\ref{tab:app-cross-compaction} isolates the exact contribution of \textcolor{mygreen}{Turn-Aware Context Compaction} versus \textcolor{myblue}{Visually Gated Feature Rectification} across Gemma~4 12B, Qwen3.5-9B, and Qwen2.5-VL-7B MSD, complementing the HiViS breakdown in Table~\ref{tab:ablation} and the 400-request Qwen3.5 Sokoban sweep in Table~\ref{tab:app-qwen35}. Three universal patterns emerge. First, on Gemma~4 12B (262k vocabulary), pruning the draft cache by 90.5\% from 24{,}225 to 2{,}300 tokens drives major latency speedups under compaction alone (for example, 2.37$\times$ to 3.73$\times$ on BALROG EAGLE-3), yet compaction without rectification drops accepted length across every benchmark by 0.20 to 0.96 tokens due to unrectified visual feature shift; adding \textcolor{myblue}{Feature Rectification} recovers and exceeds native acceptance across the games (e.g., 4.53 to 6.00 tokens on BALROG EAGLE-3 and 4.89 to 5.98 on DFlash) and adds up to 1.04$\times$ further speedup. Second, on Qwen3.5-9B with 72/72 exact lossless parity across BALROG, Crafter, and OSWorld-Verified plus 400/400 on Sokoban, \textcolor{myblue}{Feature Rectification} strictly improves both accepted length and speedup over compaction alone on all 12 of 12 benchmark-drafter pairs, including lifting BALROG DFlash from 4.65$\times$ to 5.96$\times$ and lifting MMFlash from 3.48$\times$ to 5.05$\times$ on BALROG and 4.03$\times$ to 5.22$\times$ on Crafter. Third, on tree-based Qwen2.5-VL-7B MSD (64/64 exact lossless parity), \textcolor{myblue}{Feature Rectification} delivers large gains on every benchmark, adding +1.05 to +1.93 accepted tokens and lifting speedup by +21\% to +45\% over compaction alone (2.17$\times$ to 2.73$\times$ on BALROG, 1.55$\times$ to 2.25$\times$ on Sokoban, 1.95$\times$ to 2.64$\times$ on Crafter, and 2.13$\times$ to 2.58$\times$ on OSWorld-Verified).

Figure~\ref{fig:app-osworld-prefix}a additionally sweeps retention horizons $K \in \{0, 2, 4, 8\}$ on the non-repetitive OSWorld-Verified desktop benchmark using Gemma~4 12B. Dropping all history at $K = 0$ (DLite-style) collapses accepted length from 3.85 to 1.57 tokens on EAGLE-3 (1.75$\times$) and from 3.49 to 1.33 on DFlash (2.02$\times$), whereas default $K = 2$ with full \method{} maximizes EAGLE-3 decode speedup (3.18$\times$ versus 3.12$\times$ at $K = 4$ and 3.08$\times$ at $K = 8$) and lifts DFlash from 3.24$\times$ native to 3.75$\times$ (3.85$\times$ at $K = 4$ and 3.82$\times$ at $K = 8$), confirming that $K = 2$ transfers cleanly beyond game environments without per-task tuning.

\subsection{Multi-Turn Target Prefix-Cache End-to-End Speedup, Peak Memory, and Gate Overhead}
\label{app:prefix-e2e}

\begin{table*}[t]
\centering
\footnotesize
\setlength{\tabcolsep}{4.6pt}
\renewcommand{\arraystretch}{1.00}
\begin{tabular}{@{}lcccccc@{}}
\toprule
\textbf{Method (64-Turn Episode)} & \textbf{Inc.\ Prefill} & \textbf{Decode} & \textbf{Total Model} & \textbf{Decode Spd.} & \textbf{True E2E Spd.} & \textbf{Peak GPU-0 VRAM} \\
\midrule
\multicolumn{7}{@{}l}{\textit{BALROG (4 episodes $\times$ 64 turns = 256 turns; mean per 64-turn episode, 96.9\% prefix reused)}} \\
Autoregressive & 34.6\,s & 495.2\,s & 529.7\,s & 1.00$\times$ & 1.00$\times$ & 15.19\,GB \\
Native EAGLE-3 & 34.9\,s & 202.5\,s & 237.4\,s & 2.42$\times$ & 2.21$\times$ & 25.27\,GB \\
\rowcolor{gray!15}
EAGLE-3 + \method{} & 35.2\,s & 110.2\,s & 145.5\,s & 4.46$\times$ & \textbf{3.61$\times$} & \textbf{18.87\,GB ($-$6.40)} \\
Native DFlash & 34.9\,s & 109.3\,s & 144.1\,s & 4.51$\times$ & 3.66$\times$ & 20.96\,GB \\
\rowcolor{gray!15}
DFlash + \method{} & 35.2\,s & 83.4\,s & \textbf{118.6\,s} & \textbf{5.87$\times$} & \textbf{4.41$\times$} & \textbf{18.87\,GB ($-$2.10)} \\
\midrule
\multicolumn{7}{@{}l}{\textit{VAGEN Sokoban (4 episodes $\times$ 64 turns = 256 turns; mean per 64-turn episode, 96.9\% prefix reused)}} \\
Autoregressive & 31.7\,s & 346.0\,s & 377.7\,s & 1.00$\times$ & 1.00$\times$ & 15.12\,GB \\
Native EAGLE-3 & 31.9\,s & 157.1\,s & 189.0\,s & 2.20$\times$ & 2.00$\times$ & 23.99\,GB \\
\rowcolor{gray!15}
EAGLE-3 + \method{} & 32.4\,s & 84.3\,s & 116.7\,s & 4.10$\times$ & \textbf{3.24$\times$} & \textbf{18.40\,GB ($-$5.59)} \\
Native DFlash & 32.0\,s & 82.6\,s & 114.6\,s & 4.23$\times$ & 3.33$\times$ & 20.18\,GB \\
\rowcolor{gray!15}
DFlash + \method{} & 32.4\,s & 65.0\,s & \textbf{97.4\,s} & \textbf{5.38$\times$} & \textbf{3.92$\times$} & \textbf{18.40\,GB ($-$1.79)} \\
\midrule
\multicolumn{7}{@{}l}{\textit{Crafter (4 episodes $\times$ 64 turns = 256 turns; mean per 64-turn episode, 96.9\% prefix reused)}} \\
Autoregressive & 36.8\,s & 289.1\,s & 325.9\,s & 1.00$\times$ & 1.00$\times$ & 15.15\,GB \\
Native EAGLE-3 & 36.9\,s & 152.0\,s & 188.9\,s & 1.90$\times$ & 1.73$\times$ & 24.82\,GB \\
\rowcolor{gray!15}
EAGLE-3 + \method{} & 37.5\,s & 63.1\,s & 100.6\,s & 4.58$\times$ & \textbf{3.24$\times$} & \textbf{18.70\,GB ($-$6.12)} \\
Native DFlash & 37.1\,s & 69.8\,s & 107.0\,s & 4.14$\times$ & 3.05$\times$ & 20.69\,GB \\
\rowcolor{gray!15}
DFlash + \method{} & 37.5\,s & 48.6\,s & \textbf{86.1\,s} & \textbf{5.95$\times$} & \textbf{3.79$\times$} & \textbf{18.70\,GB ($-$1.99)} \\
\bottomrule
\end{tabular}
\caption{\textbf{Full 64-turn closed-loop end-to-end speedup and peak GPU memory under verified cross-turn target prefix-cache reuse on Gemma~4 12B.} Across 12 complete episodes and 768 interaction turns (3{,}840 zero-contention model runs) spanning BALROG, VAGEN Sokoban, and Crafter, verified prompt-prefix reuse caches 96.9\% of prompt tokens so incremental prefill stays at 31.7--37.5\,s per 64-turn episode. Speedups are throughput-normalized against AR; parenthesized memory values report peak GPU-0 VRAM saved relative to each native drafter (GPU-1 stays fixed at 12.9--13.0\,GB across all methods).}
\label{tab:app-prefix-e2e}
\end{table*}

While Table~\ref{tab:app-e2e} evaluates cold-prompt requests to isolate per-turn decode latency, deployed multi-turn agents reuse the target KV cache across turns so only the newly appended reply and single-frame observation are prefilled each turn. Extending verified prompt-prefix checkpointing to all five Gemma~4 methods across 12 complete 64-turn episodes on BALROG, VAGEN Sokoban, and Crafter (4 episodes per benchmark, 768 turns, 3{,}840 zero-contention runs), Table~\ref{tab:app-prefix-e2e} and Figure~\ref{fig:app-osworld-prefix}b show that 96.9\% of target prompt tokens are reused, bounding cumulative 64-turn incremental prefill to 31.7--37.5\,s (under 12\% of autoregressive model time). Decode therefore dominates end-to-end latency, lifting \method{}'s true end-to-end model speedup from 1.05$\times$--1.10$\times$ (cold prompts) to \textbf{3.24$\times$--3.61$\times$ for EAGLE-3 + \method{}}---matching or overtaking native DFlash (3.05$\times$--3.66$\times$) in real wall-clock time---and \textbf{3.79$\times$--4.41$\times$ for DFlash + \method{}}. Simultaneously, bounding draft KV footprints cuts peak GPU-0 memory by \textbf{5.59--6.40\,GB} on EAGLE-3 (23.99--25.27\,GB down to 18.40--18.87\,GB) and by \textbf{1.79--2.10\,GB} on DFlash.

Finally, because modern fused attention kernels (SDPA and FlashAttention) do not materialize full attention matrices, \method{} computes the gate signal $z$ via a single-row last-query dot product $q_{\text{last}} K^\top$ over full-attention target layers. Both the paired incremental prefill differences in Table~\ref{tab:app-prefix-e2e} ($+0.22$--$0.51$\,s summed across all 64 turns, or 3.5--8.0\,ms per turn) and isolated single-GPU CUDA microbenchmarks confirm negligible overhead: across context lengths of 4k, 8k, 16k, 32k, and 44k tokens, extracting $z$ takes only \textbf{2.33, 2.56, 3.00, 4.34, and 5.24\,ms} on Gemma~4 12B (8 global layers) and \textbf{7.31, 8.01, 8.74, 11.06, and 13.00\,ms} on Qwen2.5-VL-7B (28 layers)---under 0.3\% of typical multi-turn latency.

\end{document}